\PassOptionsToPackage{table}{xcolor} 
\documentclass{article}

\usepackage[normalem]{ulem}
\newcommand{\keepcomment}{1} 
\ifnum\keepcomment=1
    \usepackage[colorinlistoftodos,textsize=scriptsize]{todonotes} 
    \newcommand{\stkout}[1]{\ifmmode\text{\sout{\ensuremath{#1}}}\else\sout{#1}\fi}
    \long\def\rev#1#2{{#2}}
\else
    \long\def\rev#1#2{\ignorespaces#2\ignorespaces\unskip}
    \usepackage[disable]{todonotes} 
\fi

\usepackage{iclr2027_conference,times}
\iclrfinalcopy

\usepackage[utf8]{inputenc} 
\usepackage[T1]{fontenc}    
\usepackage{hyperref}       
\usepackage{url}            
\usepackage{booktabs}       
\usepackage{amsfonts}       
\usepackage{nicefrac}       
\usepackage{microtype}      
\usepackage{xcolor}         

\usepackage{multirow}
\usepackage{makecell}
\usepackage{placeins}     
\usepackage{float}        
\usepackage{threeparttable}
\usepackage{graphicx}
\usepackage{xcolor}
\usepackage{amsmath} 
\usepackage{adjustbox}
\usepackage{tabularx}   
\usepackage{array}      
\usepackage{amssymb}    
\usepackage{siunitx} 

\usepackage{enumitem}

\usepackage{xcolor} 
\usepackage{colortbl}      

\definecolor{groupbg}{gray}{0.92}
\definecolor{oursbg}{rgb}{0.90, 0.95, 1.0}
\usepackage{calrsfs} 
\DeclareMathAlphabet{\pazocal}{OMS}{zplm}{m}{n}

\usepackage{enumitem}
\usepackage{listings}

\lstdefinestyle{promptstyle}{
  basicstyle=\ttfamily\footnotesize,
  breaklines=true,
  breakatwhitespace=false,
  columns=fullflexible,
  frame=single,
  framerule=0.3pt,
  xleftmargin=1em,
  xrightmargin=1em,
  keepspaces=true,
  showstringspaces=false
}

\title{Co-Evolving Large Language Model with Vehicle Routing Solver: An LLM-Evolved Hybrid Genetic Search}

\author{Zihao Guo$^{1}$\thanks{Equal contribution.} \ , Yiding Shi$^{2\,*}$, Xia Jiang$^{3}$, Yaoxin Wu$^{3}$, Jie Gao$^{4}$,\\
\textbf{Andrea Araldo$^{1}$, Awais Hussain Sani$^{5}$\thanks{Work done while at Hi! PARIS.}, Nassima Ould-Ouali$^{5}$, Moun\^{i}m El-Yacoubi$^{1}$}\\
$^1$Institut Polytechnique de Paris \quad
$^2$Nanyang Technological University \\
$^3$Eindhoven University of Technology \quad
$^4$Delft University of Technology \\
$^5$Hi! PARIS Center on Artificial Intelligence and Data Science
}

\begin{document}

\maketitle
\lhead{}   
\begin{abstract}
Vehicle Routing Problems (VRPs) are a fundamental class of combinatorial optimization problems aimed to find high-quality routes for vehicles under operational constraints. Despite decades of study in operations research, VRPs remain computationally challenging due to their NP-hardness, with additional difficulty introduced by the diverse constraint structures that arise across different variants. Hybrid Genetic Search (HGS) has emerged as a state-of-the-art metaheuristic framework for many VRP variants.
However, its performance still depends heavily on manually designed search operators and empirical parameter tuning, limiting its ability to adapt automatically to complex and diverse problem settings. 
To address the limitation, we propose \textbf{EvoHGS}, a large language model (LLM)-guided evolutionary framework that automatically improves HGS across the VRP family. EvoHGS integrates LLM-based heuristic generation with evolutionary search, allowing candidate HGS operators to be generated, evaluated, selected, and refined through an iterative optimization process.  To further align generation with downstream search performance, EvoHGS uses feedback collected during evolution to finetune the LLM via reinforcement learning. This enables the model to progressively produce operators that are better adapted to the search dynamics of HGS across VRP variants. 
Experiments on multiple VRP variants show that EvoHGS consistently outperforms the original HGS baseline at the scale used for evolution, remains competitive when the evolved operators are applied to larger instances, and demonstrates promising zero-shot generalization to unseen VRP variants.
\end{abstract}

\section{Introduction}
\label{sec:introduction}

Vehicle Routing Problems (VRPs) represent a fundamental class of combinatorial optimization problems with broad applications in logistics, transportation, and supply chain management~\citep{toth2014vehicle}. Because of their NP-hard nature, large-scale VRP instances (e.g., those involving hundreds of nodes) are commonly addressed by metaheuristics rather than exact optimization. Among metaheuristic methods, Hybrid Genetic Search (HGS) has emerged as one of the most effective, combining population-based exploration with local improvement and adaptive control mechanisms~\citep{vidal2022hgs}. As a result, HGS has achieved state-of-the-art (SOTA) performance on numerous benchmark instances~\citep{vidal2022hgs, vidal2012hybrid}. 
Despite its strong empirical performance, the implementation of search mechanisms in HGS still depends heavily on human expertise and extensive empirical tuning. This limitation becomes more pronounced across the diverse family of VRP variants, where differing constraint structures often hinder the transferability of mechanisms that perform well in one variant to others. Thus, there remains a critical need to enhance the adaptability and automation of HGS search mechanisms, with the goal of improving solution quality and reducing the burden of manual design~\citep{wouda2024pyvrp}.

Recent progress in large language models (LLMs) offers a promising pathway toward this goal~\citep{yang2023large,huang2025orlm,jiang2025droc,jiang2025large,zhang2025agentic}. LLMs can generate structured programs, propose algorithmic modifications, and participate in search loops for automatic heuristic design~\citep{romera2024funsearch,novikov2025alphaevolve}. Existing methods have explored LLMs as algorithm generators under an evolutionary inference-time reasoning paradigm, where candidate programs (output of the LLM) are sampled, evolved, evaluated, and selected based on performance~\citep{liu2024evolution,ye2024reevo,zhengmonte,shigeneralizable,xu2025autoep}. More recent methods further incorporate accumulated feedback or reinforcement learning to improve the generation over time~\citep{surina2025algorithm,liu2025fine,zhu2026rfthgs,huang2026calm}. 
This body of research shows that 
{LLMs can actively drive algorithm design.}

However, improving HGS requires a paradigm that differs from general LLM-based automatic heuristic design. 
Existing LLM-based methods often generate standalone heuristics or programs, whose quality can be assessed independently after execution~\citep{romera2024funsearch,liu2026eoh,ye2024reevo}. 
In contrast, HGS is an intricate pipeline in which components such as recombination, local improvement, and selection are tightly coupled~\citep{vidal2022hgs, vidal2012hybrid}. Modifying just one internal component is not an isolated event. It creates a ripple effect that drastically alters the global search trajectory and population dynamics. Consequently, the true value of an LLM-generated modification cannot be assessed in a stand-alone manner. It must be integrated into the solver and evaluated through a complete search process.
Beyond the complexity of evaluation, modifying HGS imposes strict implementation constraints. Rather than generating a loose script, the LLM must search for modifications that perfectly match the solver's interface. These modifications must compile cleanly within a hybrid C++/Python framework~\citep{wouda2024pyvrp} and preserve algorithmic invariants.
Given the complex interplay of internal components and strict implementation requirements, traditional prompt-only methods (even with inference-time reasoning) struggle to produce valid, executable improvements~\citep{jiang2024ledex, gehring2025rlef}. While large language models possess broad programming capabilities, their general prior knowledge alone is insufficient to reliably modify such a specialized framework. 
Consequently, relying solely on prompts~\citep{ye2024reevo} inevitably results in code that fails to compile or disrupts search population dynamics. This failure stems from a fundamental mismatch in distribution between the broad space of generalized code generated by LLMs and the highly constrained distribution of valid solver modifications. Overcoming this limitation requires explicitly aligning the model's generation distribution with the target framework. Moreover, optimizing an operator for a single VRP variant does not ensure its benefits to other variants~\citep{surina2025algorithm,zhu2026rfthgs}. An effective modification under one combination of constraints may offer limited gains or even degrade performance when constraints change. This motivates a further requirement for improving a unified solver such as HGS~\citep{vidal2014unified}: operator design should account for diverse constraints, and the resulting improvements should be evaluated beyond the variants used during optimization. 
To address the challenges, we propose \textbf{EvoHGS}, a training-driven LLM framework that co-evolves an LLM policy and a pool of executable HGS operator modifications. 
EvoHGS leverages Supervised Fine-Tuning (SFT) alongside Reinforcement Learning (RL). The SFT phase is crucial for adapting the LLM to output syntax-correct code modifications that seamlessly integrate into the HGS framework. Furthermore, by exposing the model to SFT data spanning six VRP variants, the LLM learns cross-variant constraint representations. As a result, EvoHGS acts as a general-purpose solver enhancer for HGS, rather than a narrow tool specialized for a single problem class.
RL uses the results from the solver as feedback to improve the LLM, which allows the LLM to generate modifications that make HGS performance better and better. During co-evolution, the LLM-based policy generates ideas for code modifications and their implementations. By evaluating candidates (both ideas and implementations) in terms of compilability, constraint feasibility, and objective performance, feedback is provided for further policy updates.

Our main contributions are summarized as follows:

(1) 
We target the automatic improvement of the HGS solver, currently the most advanced solver for VRP. The evolved algorithmic components generated by our method outperform the original HGS across six distinct VRP variants, advancing the state-of-the-art in VRP solvers.

(2) We propose \textbf{EvoHGS}, a training-driven framework where the LLM drives evolutionary search over HGS component modifications: SFT on modifications spanning multiple VRP variants enables the LLM to generate compilable code and confers generalization across the VRP family, while RL within the evolutionary loop co-evolves the LLM with the pool of modifications to further improve performance.

(3) We evaluate \textbf{EvoHGS} across multiple VRP variants and manifest consistent improvements over the original HGS baseline and a wide range of state-of-the-art baselines. The method generalizes effectively across problem scales and, more importantly, across VRP variants.

\section{Related Work}

\textbf{LLM-based Automatic Heuristic Design}
LLMs have recently emerged as powerful tools for automatic heuristic design~\citep{romera2024funsearch,novikov2025alphaevolve,lange2025shinkaevolve,liu2026eoh,wu2025efficient}. In the field of combinatorial optimization, EoH~\citep{liu2024evolution}, ReEvo~\citep{ye2024reevo}, HSEvo~\citep{dat2025hsevo} and MCTS-AHD~\citep{zhengmonte} leverage LLMs to iteratively generate and refine heuristics based on evaluation feedback. These methods iteratively generate and evaluate candidate heuristics, but keep the search strategy and LLM itself fixed throughout search.
To overcome this limitation, more recent work incorporates RL to update the LLM using search feedback~\citep{liu2025fine,zhu2026rfthgs}. EvoTune~\citep{surina2025algorithm} and CALM~\citep{huang2026calm} follow this direction by combining evolutionary search with RL-based fine-tuning. These methods co-evolve algorithmic populations with LLM parameters, using accumulated feedback to steer generation toward higher-performing regions. 
Unlike existing LLM-based heuristic designs for VRPs, we directly enhance components of state-of-the-art HGS solver rather than generate new heuristics or standalone methods.

\textbf{Conventional Solvers and Hybrid Genetic Search.}
VRPs are commonly tackled by metaheuristic algorithms such as Lin–Kernighan–Helsgaun heuristic (LKH3)~\citep{helsgaun2017extension}, Adaptive Large Neighborhood Search (ALNS)~\citep{shaw1998using,ropke2006adaptive} and Hybrid Genetic Search (HGS)~\citep{vidal2012hybrid,vidal2022hgs}. Among these, HGS is particularly notable for combining population-based exploration with efficient local search neighborhoods and advanced diversity control across feasible and infeasible subpopulations. Its generality across a broad family of VRP variants was established through a unified solution framework~\citep{vidal2014unified}, some modern open-source implementations such as PyVRP~\citep{wouda2024pyvrp} have been developed based on its scalability and modularity. Despite its effectiveness, HGS depends on carefully designed internal components, which are typically tuned through domain expertise. Recent work has begun using LLMs to automate this design process~\citep{kikuta2024routeexplainer,li2025ars,tran2025large,hottung2025vrpagent,zhu2026rfthgs,malik2026pyvrpplus}. RFTHGS~\citep{zhu2026rfthgs} uses reinforcement learning (RL) to adapt large language models (LLMs) for improving HGS components, while PyVRP+~\citep{malik2026pyvrpplus} applies metacognitive prompting to evolve multiple HGS components through structured cycles. However, RFTHGS trains the LLM with RL before search and targets CVRP only, while PyVRP+ only prompts a fixed LLM. 
\rev{In contrast, EvoHGS first applies SFT, which injects constraint knowledge shared across VRP variants and adapts the LLM to the solver interface to reduce invalid code; RL inside the evolutionary loop then further improves performance.}
{Neither is enough for improving a mature, interface-constrained solver such as HGS-PyVRP, where an operator must follow the interfaces and conventions of its codebase. 
EvoHGS therefore introduces a novel training framework. SFT first teaches the LLM these interfaces and conventions across VRP variants, 
and RL then co-evolves the LLM with the operator pool, so that solver feedback improves the LLM, and the better operators it generates become parents for the next rounds.
}

\textbf{Neural Solvers for VRPs.}
Neural solvers either construct solutions autoregressively~\citep{kool2018attention,kwon2020pomo,zhou2024mvmoe,berto2025routefinder,jiang2026learning} or iteratively refine them with learned operators~\citep{d2020learning,ma2023learning,hottung2022neural} ($\S$~\ref{app:related_neural}). In contrast, our approach does not learn a solver from scratch; instead, it improves an existing high-performance solver, HGS, by modifying its internal behavior via LLM while preserving its overall structure.

\begin{figure}[t]
  \centering
  \includegraphics[width=0.95\textwidth]{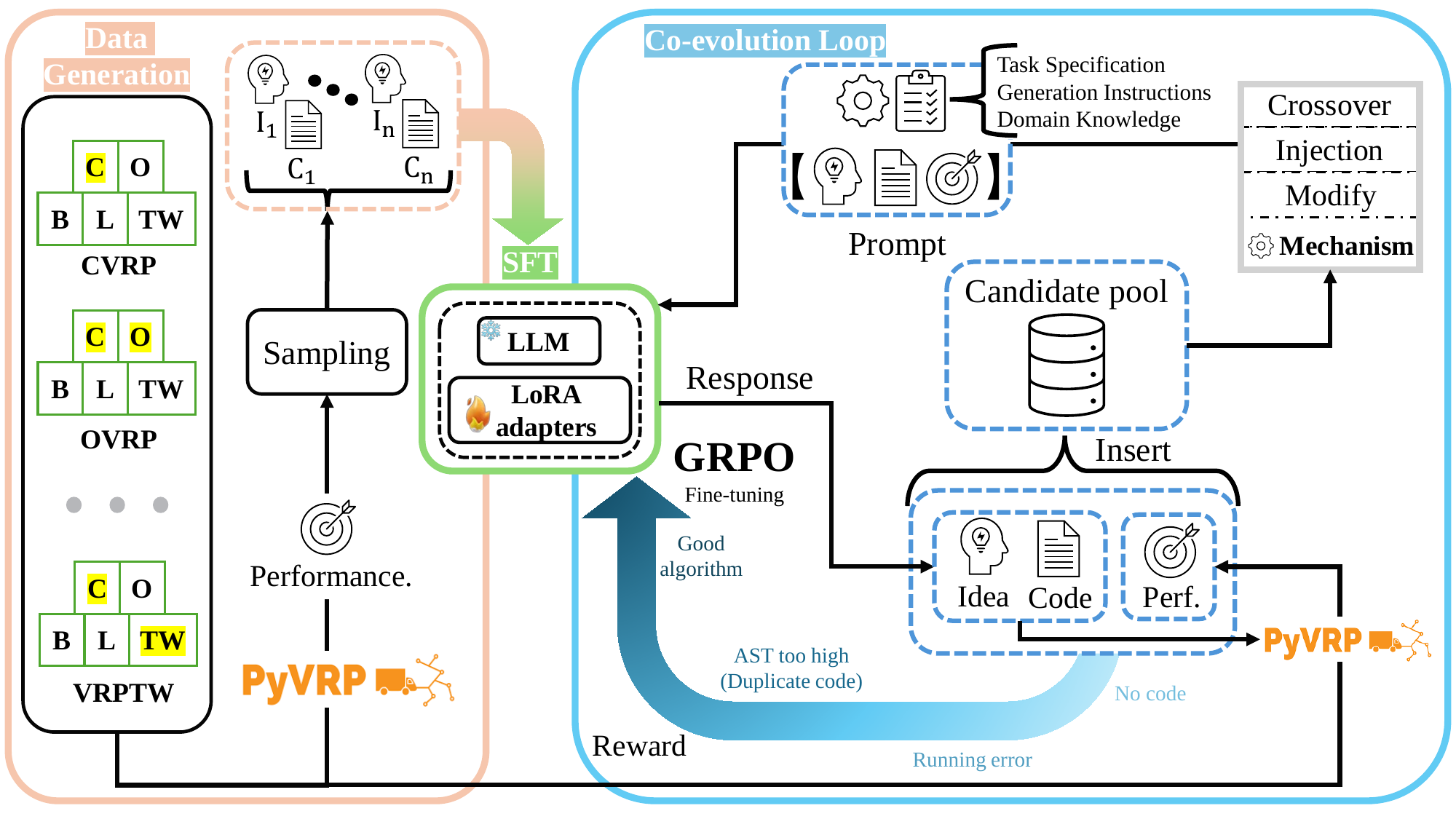}
    \caption{\textbf{The framework of EvoHGS}. During data generation, we (1) generate VRP training instances following the MVMoE~\citep{zhou2024mvmoe} setup; (2) derive HGS-compatible operator implementations through ReEvo~\citep{ye2024reevo}; and (3) extract conceptual modification ideas through LLM-based code analysis. See $\S$~\ref{app:sft_data} for comprehensive details.}
  \label{fig:pipeline}
\end{figure}


\section{Problem Statement}
\label{sec:problem}

Hybrid Genetic Search (HGS) represents the state-of-the-art for solving typical VRPs~\citep{santini2023decomposition}. In this paper, we introduce a new avenue for leveraging large language models (LLMs) to further improve performance. A VRP instance requires constructing a set of routes that serve all customers while satisfying problem-specific constraints and minimizing the total cost.
In this work, we consider a family of VRPs characterized by common practical constraints, including capacity limits, open routes, backhaul requirements, duration constraints, and time windows.~\footnote{Definitions of the VRP variants used in this paper are given in $\S$~\ref{app:vrps}.}
Let $\pazocal{T}$ denote the set of VRPs with input space $\pazocal{X}$ and solution space $\pazocal{S}$. 
Instead of optimizing the full HGS framework, we restrict our attention to the crossover operators, which are central to any genetic search framework, while keeping all other components fixed.
Let $\pazocal{H}$ denote the space of feasible crossover operators, i.e., executable implementations that satisfy structural and interface constraints and can be successfully integrated into HGS. A crossover operator is then defined as 
an implementation $c \in \pazocal{H}$.
Given a fixed set of VRP instances $\pazocal{D} \subset \pazocal{X}$ and an instance-dependent objective function $f_x:\pazocal{S}\rightarrow\mathbb{R}$, where lower values indicate better solutions, let $\mathfrak{S}(c,x)$ denote the solution returned by HGS with crossover operator $c$ on instance $x$. We define the performance of $c$ as:
\begin{equation}
\label{eq:performance}
g(c)
=
-\frac{1}{|\pazocal{D}|}
\sum_{x\in \pazocal{D}}
f_x\!\left(\mathfrak{S}(c,x)\right).
\end{equation}
Larger values of $g(c)$ correspond to better performance,  considering the common cost minimization setting in VRPs.
The goal of \textbf{EvoHGS} is to identify the optimal crossover operator within the feasible space $\pazocal{H}$, $
c^* = \arg\max_{c \in \pazocal{H}} g(c)$. 
In particular, let $c^{(0)} \in \pazocal{H}$ denote the original HGS crossover operator.
EvoHGS co-evolves HGS-compatible crossover operators and the LLM policy that generates them, aiming to find operators $c \in \pazocal{H}$ such that
$g(c) > g(c^{(0)})$.


\section{Methodology}
\label{sec:method}

As illustrated in Figure~\ref{fig:pipeline}, EvoHGS automates the design of crossover operators across multiple VRP variants through a closed-loop evolutionary search, integrated with LLM training for generating effective HGS-compatible code modifications.  
Specifically, we first initialize the LLM via supervised fine-tuning (SFT) ($\S$~\ref{sec4:sft}) to establish a strong structural prior; this enables the model to generate conceptually coherent ideas and translate them into HGS-compatible functional code that satisfies all syntactic and interface constraints.
During the search phase ($\S$~\ref{sec4:evo}), the LLM iteratively synthesizes new candidate implementations of crossover operators in an evolutionary manner, guided by top-performing preceding implementations. These candidates are integrated into HGS through incremental compilation and evaluated on the fixed VRP instance set $\pazocal{D}$.
Crucially, we also introduce synchronous reinforcement learning (RL) updates ($\S$~\ref{sec4:rl}), allowing the LLM to co-evolve with the operators. The co-evolving process enables the LLM to continuously refine its generation, leading to more effective implementations based on experience with previously designed crossover operators.


\subsection{Supervised Fine-Tuning (SFT)}
\label{sec4:sft}
Redesigning and optimizing HGS workflows requires training on a specific VRP dataset to inject domain knowledge into the LLM, motivating us to initialize it with an SFT stage. Unlike many language reasoning tasks that rely on costly human annotations, our SFT process is built on an automated data pipeline driven by evolutionary search. 
Each SFT example pairs a prompt with a target output consisting of a modification idea and its HGS-compatible crossover implementation evolved with ReEvo~\citep{ye2024reevo} (see Figure~\ref{fig:pipeline} and Appendix~\ref{app:sft_data} for details).

%
With this dataset, we fine-tune the LLM to generate valid crossover implementations $c \in \pazocal{H}$. Specifically, we use an instruction prompt that directs the model to act as an expert algorithm designer, translating ideas for modifications into executable implementations. This input prompt is conditioned on a precise problem specification. To support generalization across different problems, we consider a family of VRP variants,
$\pazocal{T}=\{\textsc{cvrp}, \textsc{ovrp}, \textsc{ovrptw}, \textsc{vrpb}, \textsc{vrpl}, \textsc{vrptw}\}$,
and treat each task $\tau \in \pazocal{T}$ as the context. The prompting can be defined by $q=\phi(\tau)$. Here, $\phi(\cdot)$ maps the task to a comprehensive textual prompt that 
outlines the specific constraints of $\tau$, 
incorporates shared codebase knowledge (such as the strict interface definitions and essential data structures required for seamless integration), 
and provides the original HGS crossover operator 
as a baseline (see $\S$~\ref{app:prompts} for details).

The LLM first generates a textual description of the intended modification \(r^{\text{idea}}\), followed by the corresponding code implementation \(r^{\text{code}}\).
We denote the target response as a sequence $y = (y_1, \dots, y_n)$.
The SFT objective is
\begin{equation}
\pazocal{L}_{\text{SFT}}(\theta)
=
-
\sum_{(q,y)\in\pazocal{D}_{\text{SFT}}}
\sum_{i \in \pazocal{J}_{\text{sup}}}
\log P_{\theta}\!\left(y_i \mid q, y_{<i}\right),
\end{equation}
where $\pazocal{J}_{\text{sup}}$ represent the token indices for $r^{\text{idea}}$ and $r^{\text{code}}$, while $\pazocal{D}_{\text{SFT}}$ represents the multi-task SFT dataset. Instead of merely memorizing token sequences, the SFT objective forces the LLM to align VRP specifics (e.g., constraints)  with the code's structural logic, thereby internalizing the strict structural and interface requirements of HGS. 
As our training data spans various problem scales and routing constraints, the model captures transferable algorithmic patterns across different VRP variants. To make this process computationally practical, we apply LoRA~\citep{hu2022lora} that reduces memory and optimization cost without degrading LLM capacity. Ultimately, the SFT stage equips LLM to reliably produce syntactically valid and HGS-compatible implementations, establishing a stable initialization for subsequent co-evolution loop~($\S$~\ref{sec4:Co-evo}).

\subsection{Co-evolution Loop}
\label{sec4:Co-evo}
Building upon the SFT-initialized LLM, EvoHGS introduces a closed loop where \textbf{Evolutionary Search} and \textbf{Reinforcement Learning} alternately operate to \textbf{co-evolve} the LLM policy alongside a pool of candidate operators. The evolutionary search generates new candidates that are executed to provide performance feedback, using which the RL module directly optimizes the LLM. In return, the improved LLM generates higher-quality operators that are returned to the candidate pool (an evolving collection of the best-performing crossover operators found so far).

\subsubsection{Evolutionary Operator Generation}
\label{sec4:evo}

EvoHGS evolves HGS's crossover operators through  a set of \textbf{evolutionary mechanisms} $\Omega$: \textbf{E1} (crossover), \textbf{M1} (injection) and \textbf{M2} (modification). At each iteration, EvoHGS first samples an evolutionary mechanism from $\Omega$ and selects the required parent crossover operator(s) from the current candidate pool. The LLM then generates a modification idea conditioned on the selected evolutionary mechanisms and the parent candidate operator(s), and converts it into executable code. 
The \textbf{M2} evolutionary mechanisms also serve to initialize the search by mutating the original HGS operator.

Each mechanism corresponds to a distinct type of change. 
\textbf{E1} combines key modifications from two parent candidates into a single coherent offspring. 
\textbf{M1} preserves the core structure of a parent while introducing a fresh implementation for variety. This prevents the model from repeating the various ideas explored in recent iterations.
\textbf{M2} modifies a single part of the parent candidate while keeping its overall structure unchanged. 
At iteration $t$, EvoHGS maintains a pool of feasible crossover operators
\[
\pazocal{P}_t=\{c_t^{(1)},\ldots,c_t^{(n_t)}\}\subseteq \pazocal{H},
\qquad n_t \le L_p.
\]
Each crossover operator $c\in \pazocal{P}_t$ is associated with a natural-language modification description $\textit{idea}(c)$, its implementation $\textit{code}(c)$, and its evaluated performance $g(c)$ on $\pazocal{D}$. The pool is ordered by $g(\cdot)$ in descending order.
At each iteration, an evolutionary mechanism $m_t$ is chosen uniformly at random among \textbf{E1}, \textbf{M1} and \textbf{M2}. Specifically, during initialization, EvoHGS exclusively applies \textbf{M2} to promote exploration and rapidly construct the initial candidate pool.

\textbf{Selection and filtering.}
Parent selection depends on performance. Let \(c_t^{(k)}\) denote the $k$-th ranked candidate in \(\pazocal{P}_t\). 
For single-parent mechanisms (\textbf{M1}, \textbf{M2}), a parent is sampled by probability:
\begin{equation}
\Pr\!\left(c_t^{(k)}\right)
=
\frac{k^{-1}}{\sum_{j=1}^{n_t} j^{-1}},
\qquad k=1,\ldots,n_t.
\end{equation}
For the two-parent mechanism \textbf{E1}, the first parent ($c_1$) is selected based on performance, exactly like the single-parent mechanisms. For the second parent, EvoHGS balances exploitation and exploration: it either uses the same performance-based rule or, with probability \(p_{\text{div}}\), actively seeks a structurally different partner. This diversity-driven selection favors candidates that are dissimilar to $c_1$:
$\Pr_{\text{div}}\!\left(c \mid c_1\right)
\propto
1 - s_{\text{AST}}(c,c_1)$,
where $s_{\text{AST}}(\cdot,\cdot)$ measures the structural similarity between two operators based on their Abstract Syntax Trees (ASTs), with details provided in $\S$~\ref{app:exp_rlft}.
Prior to evaluation, EvoHGS filters out candidate operators that fail to compile or violate interface constraints. It then applies AST-based deduplication to eliminate structural clones.


\textbf{Pool Update.} After evaluation, crossover operators are deduplicated via AST to retain only the top-performing instance of each unique logic. To prevent search stagnation, the pool is collapsed and rebuilt once no new global best has been found for several rounds.\footnote{More details can be found in $\S$~\ref{app:pool_recovery}.} As Figure~\ref{fig:operator_trajectory} shows, such resets restore exploration during stagnation without compromising the best operator found so far.

\subsubsection{Reinforcement Learning}
\label{sec4:rl}

The evolutionary search ($\S$~\ref{sec4:evo}) identifies candidate operators, yet the resulting successful cases remain external samples in the candidate pool. To internalize these discoveries and update the model's underlying generation logic, EvoHGS employs a Reinforcement Learning (RL) phase. This involves a co-evolutionary cycle: the evolutionary mechanisms \textbf{evolve improved offspring} from the current pool, while the RL module exploits the discoveries to update the model's generation policy, thereby enabling the LLM to produce better code for the next iteration.

At each iteration $t$, the LLM samples a batch of $I$ candidate operators $\{o_i\}_{i=1}^{I}$, which are instantiated and evaluated on instances $x \in \pazocal{D}$. Each candidate $o_i$ is assigned a reward $r(o_i)$ based on its feasibility and performance. 
The LLM's policy is then updated using Group Relative Policy Optimization (GRPO)~\citep{shao2024deepseekmath}, 
{shifting generation policy toward} higher-reward operators.

\textbf{Constraint Mapping and Penalties.}
Invalid candidates receive a discrete penalty $\psi(o)<0$ according to the type and severity of the failure, including \textbf{format}, \textbf{compilation} and \textbf{runtime} failures, while an \textbf{anti-plagiarism} penalty applies to candidates whose AST distance from the original HGS operator falls below a threshold $\eta$ (detailed values and threshold are provided in $\S$~\ref{app:exp_rlft}).

\textbf{Reward Function.}
Candidates that pass all validity checks receive a continuous performance reward based on their improvement over the baseline operator $c^{(0)}$:
\begin{equation}
\Delta_{\text{base}}(c_{\text{new}}, c^{(0)}) = g(c_{\text{new}}) - g(c^{(0)}),
\end{equation}
where $g(\cdot)$ denotes the objective performance defined in Eq.~\eqref{eq:performance}. The final reward $r(o)$ is defined as:
\begin{equation}
r(o)=
\begin{cases}
\psi(o), & \text{if } o \in \pazocal{I},\\[4pt]
-\alpha + \beta\,\Delta_{\text{base}}, & \text{if } \Delta_{\text{base}} \le 0, \\[4pt]
1 + \Delta_{\text{base}}, & \text{if } \Delta_{\text{base}} > 0,
\end{cases}
\label{eq:reward}
\end{equation}
where $\alpha$ and $\beta$ are hyperparameters controlling the reward scaling, and $\pazocal{I}$ represents the set of penalized (invalid or plagiarized) candidates. 
By strictly anchoring rewards to relative performance, candidates that fall short of the baseline remain penalized, whereas successful modifications receive positive rewards proportional to their performance gains.
%
We apply group-level advantage normalization~\citep{shao2024deepseekmath} to stabilize policy updates across reward scales~($\S$~\ref{app:exp_rlft}).

\section{Experiments}
\label{sec5:exp}

In this section, we evaluate the generalization capabilities of EvoHGS across two critical dimensions: cross-scale generalization to larger problem instances ($\S$~\ref{sec5_1:seen}) and zero-shot transfer to unseen routing constraints ($\S$~\ref{sec5_2:unseen}). To this end, our main comparison benchmarks six representative VRP variants across sizes of 100, 500, and 1000 nodes (50 test instances per setting) to assess scale scalability. Furthermore, we evaluate structural generalization on ten additional unseen variants (detailed in $\S$~\ref{app:vrps}).
We use Qwen3-8B~\citep{yang2025qwen3} as the backbone model for EvoHGS.
SFT was conducted on a single 48-GB NVIDIA RTX A6000 GPU, and evaluations used two such GPUs. Aside from a one-time 8\,h SFT overhead, an EvoHGS run requires an average of 6.8\,h. This is highly competitive with ReEvo (7.5\,h) and significantly faster than OpenEvolve (30.8\,h) (see $\S$~\ref{app:additional-wall-clock}). 
Further details are provided in $\S$~\ref{app:exp}, and the source code will be made publicly available.

\begin{table*}[t]
\centering
\caption{\textbf{Performance on six VRP variants with 100-, 500-, and 1000-node instances.}
All models are trained or evolved only on instances with $n=100$.
{Gaps (\%) are computed relative to HGS-PyVRP. Bold indicates the lowest gap per column and negative gaps are underlined.}}
\label{tab:vrp_benchmark_six_variants}

\scriptsize
\setlength{\tabcolsep}{2.4pt}
\renewcommand{\arraystretch}{1.05}

\resizebox{\textwidth}{!}{%
\begin{tabular}{c|cccccc|cccccc|cccccc}
\toprule
\multirow{3}{*}{\textbf{Method}}
& \multicolumn{6}{c|}{\textbf{CVRP}}
& \multicolumn{6}{c|}{\textbf{OVRP}}
& \multicolumn{6}{c}{\textbf{VRPB}} \\
\cmidrule(lr){2-7}\cmidrule(lr){8-13}\cmidrule(lr){14-19}
& \multicolumn{2}{c}{$n=100$}
& \multicolumn{2}{c}{$n=500$}
& \multicolumn{2}{c|}{$n=1000$}
& \multicolumn{2}{c}{$n=100$}
& \multicolumn{2}{c}{$n=500$}
& \multicolumn{2}{c|}{$n=1000$}
& \multicolumn{2}{c}{$n=100$}
& \multicolumn{2}{c}{$n=500$}
& \multicolumn{2}{c}{$n=1000$} \\
& \textbf{Obj} & \textbf{Gap$\downarrow$}
& \textbf{Obj} & \textbf{Gap$\downarrow$}
& \textbf{Obj} & \textbf{Gap$\downarrow$}
& \textbf{Obj} & \textbf{Gap$\downarrow$}
& \textbf{Obj} & \textbf{Gap$\downarrow$}
& \textbf{Obj} & \textbf{Gap$\downarrow$}
& \textbf{Obj} & \textbf{Gap$\downarrow$}
& \textbf{Obj} & \textbf{Gap$\downarrow$}
& \textbf{Obj} & \textbf{Gap$\downarrow$} \\
\midrule
HGS-PyVRP
& 15.785 & * & 37.743 & * & 51.313 & *
& 10.004 & * & 23.212 & * & 32.895 & *
& 14.314 & * & 33.833 & * & 47.632 & * \\
OR-Tools$^{\#}$
& 16.265 & 3.04 & 40.994 & 8.61 & 55.904 & 8.95
& 10.189 & 1.85 & 25.817 & 11.22 & 37.561 & 14.18
& 14.682 & 2.57 & 37.301 & 10.25 & 53.120 & 11.52 \\
\midrule
POMO 
& 15.975 & 1.20 & 41.286 & 9.39 & 63.182 & 23.13
& 10.413 & 4.09 & 27.300 & 17.61 & 47.595 & 44.69
& 16.686 & 16.57 & 45.822 & 35.44 & 73.554 & 54.42 \\
MVMoE/4E
& 15.946 & 1.02 & 40.519 & 7.36 & 88.649 & 72.76
& 10.384 & 3.80 & 31.428 & 35.40 & 83.853 & 154.91
& 16.722 & 16.82 & 49.539 & 46.42 & 110.564 & 132.12 \\
MVMoE/4E-L
& 15.972 & 1.18 & 44.190 & 17.08 & 71.863 & 40.05
& 10.402 & 3.98 & 28.531 & 22.91 & 49.762 & 51.28
& 16.652 & 16.33 & 47.118 & 39.27 & 80.029 & 68.02 \\
RF-POMO
& 16.051 & 1.69 & 40.874 & 8.30 & 60.302 & 17.52
& 10.429 & 4.25 & 26.524 & 14.27 & 41.953 & 27.54
& 14.940 & 4.37 & 40.543 & 19.83 & 62.190 & 30.56 \\
RF-MoE-L
& 16.018 & 1.48 & 40.633 & 7.66 & 61.304 & 19.47
& 10.384 & 3.80 & 26.480 & 14.08 & 42.830 & 30.20
& 14.856 & 3.79 & 39.462 & 16.64 & 81.922 & 71.99 \\
RF-transformer
& 16.008 & 1.41 & 42.263 & 11.98 & 62.051 & 20.93
& 10.384 & 3.80 & 28.303 & 21.93 & 44.462 & 35.16
& 14.831 & 3.61 & 41.741 & 23.37 & 62.781 & 31.80 \\
\midrule
ReEvo
& 15.781 & \underline{-0.02} & 37.800 & 0.15 & 51.327 & \textbf{0.03}
& 9.995 & \underline{-0.10} & 23.246 & 0.15 & 32.916 & 0.07
& 14.304 & \underline{-0.07} & 33.874 & 0.12 & 47.656 & 0.05 \\
OpenEvolve
& 15.805 & 0.13 & 37.954 & 0.56 & 51.589 & 0.54
& 10.001 & \underline{-0.03} & 23.248 & 0.15 & 32.913 & \textbf{0.06}
& 14.315 & 0.01 & 33.890 & 0.17 & 47.702 & 0.15 \\
EvoTune
& 15.822 & 0.24 & 38.006 & 0.70 & 51.573 & 0.51
& 10.014 & 0.10 & 23.299 & 0.37 & 33.004 & 0.33
& 14.329 & 0.10 & 33.933 & 0.30 & 47.753 & 0.25 \\
\midrule
\textbf{EvoHGS}
& 15.760 & \underline{\textbf{-0.16}} & 37.763 & \textbf{0.05} & 51.346 & 0.06
& 9.992 & \underline{\textbf{-0.13}} & 23.212 & \textbf{0.00} & 32.928 & 0.10
& 14.299 & \underline{\textbf{-0.11}} & 33.814 & \underline{\textbf{-0.06}} & 47.517 & \underline{\textbf{-0.24}} \\
\midrule
\multirow{3}{*}{\textbf{Method}}
& \multicolumn{6}{c|}{\textbf{VRPTW}}
& \multicolumn{6}{c|}{\textbf{VRPL}}
& \multicolumn{6}{c}{\textbf{OVRPTW}} \\
\cmidrule(lr){2-7}\cmidrule(lr){8-13}\cmidrule(lr){14-19}
& \multicolumn{2}{c}{$n=100$}
& \multicolumn{2}{c}{$n=500$}
& \multicolumn{2}{c|}{$n=1000$}
& \multicolumn{2}{c}{$n=100$}
& \multicolumn{2}{c}{$n=500$}
& \multicolumn{2}{c|}{$n=1000$}
& \multicolumn{2}{c}{$n=100$}
& \multicolumn{2}{c}{$n=500$}
& \multicolumn{2}{c}{$n=1000$} \\
& \textbf{Obj} & \textbf{Gap$\downarrow$}
& \textbf{Obj} & \textbf{Gap$\downarrow$}
& \textbf{Obj} & \textbf{Gap$\downarrow$}
& \textbf{Obj} & \textbf{Gap$\downarrow$}
& \textbf{Obj} & \textbf{Gap$\downarrow$}
& \textbf{Obj} & \textbf{Gap$\downarrow$}
& \textbf{Obj} & \textbf{Gap$\downarrow$}
& \textbf{Obj} & \textbf{Gap$\downarrow$}
& \textbf{Obj} & \textbf{Gap$\downarrow$} \\
\midrule
HGS-PyVRP
& 25.178 & * & 94.474 & * & 182.073 & *
& 15.695 & * & 37.045 & * & 50.445 & *
& 14.092 & * & 48.522 & * & 84.314 & * \\
OR-Tools$^{\#}$
& 26.181 & 3.98 & 100.598 & 6.48 & 191.920 & 5.41
& 16.128 & 2.76 & 39.924 & 7.77 & 54.805 & 8.64
& 14.409 & 2.25 & 51.615 & 6.37 & 88.959 & 5.51 \\
\midrule
POMO
& 26.370 & 4.73 & 116.823 & 23.66 & 243.990 & 34.01
& 15.857 & 1.03 & 40.437 & 9.16 & 62.275 & 23.45
& 14.983 & 6.32 & 66.231 & 36.50 & 139.080 & 64.95 \\
MVMoE/4E
& 26.220 & 4.14 & 118.077 & 24.98 & 263.258 & 44.59
& 15.814 & 0.76 & 46.354 & 25.13 & 94.024 & 86.39
& 14.897 & 5.71 & 71.671 & 47.71 & 177.306 & 110.29 \\
MVMoE/4E-L
& 26.254 & 4.27 & 118.418 & 25.34 & 263.453 & 44.70
& 15.833 & 0.88 & 43.435 & 17.25 & 71.679 & 42.09
& 14.931 & 5.95 & 63.024 & 29.89 & 143.593 & 70.31 \\
RF-POMO
& 31.072 & 23.41 & 137.045 & 45.06 & 282.031 & 54.90
& 15.912 & 1.38 & 40.062 & 8.14 & 59.173 & 17.30
& 17.392 & 23.42 & 67.871 & 39.88 & 126.630 & 50.19 \\
RF-MoE-L
& 30.981 & 23.05 & 135.774 & 43.72 & 270.820 & 48.74
& 15.908 & 1.36 & 39.961 & 7.87 & 62.139 & 23.18
& 17.304 & 22.79 & 66.301 & 36.64 & 122.933 & 45.80 \\
RF-transformer
& 32.942 & 30.84 & 145.432 & 53.94 & 311.695 & 71.19
& 15.889 & 1.24 & 41.417 & 11.80 & 61.072 & 21.07
& 18.040 & 28.02 & 71.476 & 47.31 & 142.664 & 69.21 \\
\midrule
ReEvo
& 25.150 & \underline{-0.11} & 94.502 & 0.03 & 182.075 & 0.00
& 15.712 & 0.11 & 37.154 & 0.29 & 50.576 & 0.26
& 14.069 & \underline{\textbf{-0.16}} & 48.571 & 0.10 & 84.341 & 0.03 \\
OpenEvolve
& 25.262 & 0.34 & 95.044 & 0.60 & 182.965 & 0.49
& 15.720 & 0.16 & 37.216 & 0.46 & 50.701 & 0.51
& 14.114 & 0.15 & 49.034 & 1.06 & 85.078 & 0.91 \\
EvoTune
& 25.201 & 0.09 & 94.733 & 0.27 & 182.389 & 0.17
& 15.704 & 0.06 & 37.092 & 0.13 & 50.482 & \textbf{0.07}
& 14.096 & 0.02 & 48.713 & 0.40 & 84.617 & 0.36 \\
\midrule
\textbf{EvoHGS}
& 25.126 & \underline{\textbf{-0.21}} & 94.433 & \underline{\textbf{-0.04}} & 181.880 & \underline{\textbf{-0.11}}
& 15.672 & \underline{\textbf{-0.14}} & 37.041 & \underline{\textbf{-0.01}} & 50.487 & 0.08
& 14.071 & \underline{-0.15} & 48.467 & \underline{\textbf{-0.11}} & 84.076 & \underline{\textbf{-0.28}} \\
\bottomrule
\end{tabular}%
}

{\raggedright \footnotesize
\textit{Note}: $^*$ denotes the HGS-PyVRP reference objective used for gap computation.
OR-Tools$^{\#}$ uses a 300\,s time limit.
All LLM-based heuristic design methods are evaluated under the same fixed budget of 1000 queries per variant.
LLM entries are means over evolution runs; mean $\pm$ SD and aggregation protocol are in $\S$~\ref{app:full_llm_statistics}.
\par}
\end{table*}

\textbf{Baselines.}
To evaluate EvoHGS, we compare it against three categories of baselines: 
(1) \textbf{Traditional VRP solvers} such as OR-Tools~\citep{ortools} and HGS-PyVRP~\citep{wouda2024pyvrp}; 
(2) \textbf{Neural combinatorial optimization (NCO) }methods including POMO~\citep{kwon2020pomo}, MVMoE~\citep{zhou2024mvmoe}, and RouteFinder-based models~\citep{berto2025routefinder}; 
and (3) \textbf{LLM-based automated heuristic design (LLM-AHD)} approaches, including methods without LLM fine-tuning, such as ReEvo~\citep{ye2024reevo} and OpenEvolve~\citep{sharma5openevolve} and methods with LLM fine-tuning such as EvoTune~\citep{surina2025algorithm}.
Notably, AlphaEvolve~\citep{novikov2025alphaevolve} has not released its official source code, we therefore include OpenEvolve~\citep{sharma5openevolve}, an open-source community implementation inspired by AlphaEvolve.
Among the HGS-specific methods, RFTHGS~\citep{zhu2026rfthgs} is designed for CVRP only; we compare against it on CVRPLIB in $\S$~\ref{app:cvrplib_rfthgs}, where neither our reproduction nor its released operators achieve a statistically significant gain over HGS-PyVRP, even though its original training is computationally heavy, requiring eight GPUs.
For solver-based baselines, HGS-PyVRP is run with a maximum of \textbf{1000 iterations}, while OR-Tools is evaluated with a \textbf{300\,s time limit}. 
EvoHGS adopts the same HGS evaluation budget of \textbf{1000 iterations} for each candidate strategy generated.
To ensure a fair comparison among LLM-based AHD methods, ReEvo and OpenEvolve are evaluated using GPT-5-nano~\citep{singh2025openai}, whereas EvoTune and EvoHGS use Qwen3-8B~\citep{yang2025qwen3} under the same open-weight model setting; all LLM-based AHD methods are evaluated under a fixed budget of \textbf{1000 queries}.

\vspace{-8pt}
\subsection{Performance on In-Distribution VRP Variants}
\label{sec5_1:seen}
\begin{figure}[t]
\centering

\begin{minipage}[c]{0.49\linewidth}
\centering
\small
\setlength{\tabcolsep}{3.0pt}
\renewcommand{\arraystretch}{1.08}

\resizebox{\linewidth}{!}{
\begin{tabular}{ccc}
\toprule
\textbf{Variant} & \textbf{Gap (\%) $\downarrow$} & \textbf{Compilable (\%) $\uparrow$} \\
\midrule
HGS-PyVRP & * & -- \\
\midrule
\rowcolor{groupbg}
\multicolumn{3}{c}{\textit{LLM-based AHD: \textbf{GPT-5-nano}}} \\
\midrule
w/o SFT, w/ Evo & \underline{-0.12} & 46.0 \\
\midrule
\rowcolor{groupbg}
\multicolumn{3}{c}{\textit{LLM-based AHD: \textbf{Qwen3-8B}}} \\
\midrule
w/o SFT, w/ Evo & \underline{-0.08} & 25.1 \\
w/ SFT, w/ Evo  & \underline{-0.13} & 85.3 \\
\midrule
\rowcolor{oursbg}
\textbf{Ours (SFT + Evo + GRPO)} & \underline{\textbf{-0.17}} & \textbf{92.6} \\
\bottomrule
\end{tabular}
}
\end{minipage}
\hfill
\begin{minipage}[c]{0.49\linewidth}
\centering
\includegraphics[width=\linewidth]{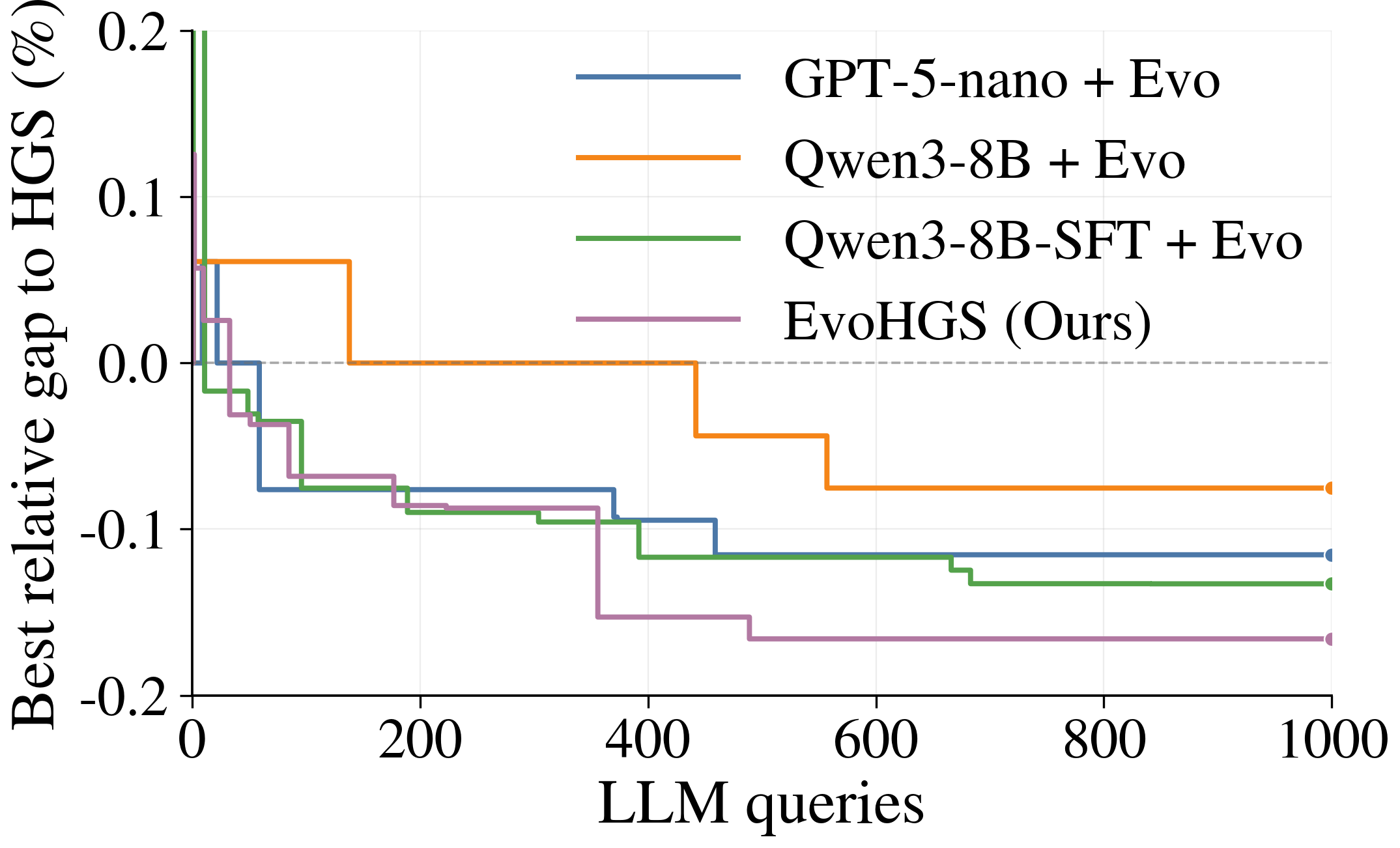}
\end{minipage}

\caption{
\textbf{Ablation study on CVRP.}
\textbf{Left:} Best-run performance of each configuration under a fixed budget of 1000 LLM queries.
\textbf{Right:} Evolution of the best gap across different LLM variants.
\textbf{Compilable} denotes \rev{the percentage of generated candidates that can be successfully compiled and evaluated.}{the proportion of LLM generations passing code extraction, PyVRP compilation, and error-free HGS execution.}
$^*$ indicates the reference objective used for gap computation.
Notation follows Table~\ref{tab:vrp_benchmark_six_variants}.
}

\label{fig:ablation_combined}
\end{figure}

Table~\ref{tab:vrp_benchmark_six_variants} reports the main comparison on six VRP variants used during evolution, namely CVRP, OVRP, VRPB, VRPTW, VRPL, and OVRPTW.
Our primary evaluation focuses on evolving the selective route exchange (SREX) crossover operator within HGS-PyVRP, a mature operator repeatedly refined by experts~\citep{nagata2010memetic,blocho2017lcs} and hence a stringent test for EvoHGS ($\S$~\ref{app:srex_choice}). On CVRPLIB, varying the HGS budget from 800 to 1200 iterations, EvoHGS lowers the mean gap at every budget with runtime comparable to HGS-PyVRP ($\S$~\ref{app:cvrplib_rfthgs}). Beyond crossover, applying EvoHGS to population management (POP), which leaves more room for improvement, yields larger gains of up to $0.83\%$ over HGS-PyVRP on the unseen variant OVRPBL ($\S$~\ref{app:pop}).
The NCO baselines are trained on 100-node instances; similarly, the LLM-based heuristic design methods use 100-node instances during evolutionary search.
Evaluation on 500- and 1000-node instances therefore measures whether the learned or evolved operators remain effective beyond the scale used during training or search.
We use the HGS-PyVRP solver~\citep{wouda2024pyvrp}, limited to 1000 iterations, as our baseline. The performance of each evaluated method is reported as the percentage gap of its objective value relative to this baseline. Accordingly, a smaller gap denotes better performance, and a negative gap indicates an improvement over HGS-PyVRP.

The comparison in Table~\ref{tab:vrp_benchmark_six_variants}  {\textbf{reveals two key observations}} that highlight the distinctive strengths of EvoHGS. \textbf{First}, the results expose a fundamental limitation of directly learning to construct VRP solutions from scratch.
NCO baselines can perform competitively near the training scale (100 nodes), but their gaps deteriorate sharply on larger instances, especially under additional routing constraints.
\textbf{Second}, among LLM-based heuristic design methods, the central challenge is not only generating syntactically plausible code, but generating modifications that remain useful after being integrated into a mature HGS pipeline.
Existing baselines such as ReEvo, OpenEvolve and EvoTune can occasionally find beneficial changes, but their gains are inconsistent across tasks and scales, as code-level modifications may interfere with HGS population diversity, local search, or constraint handling.
This issue becomes more pronounced on constrained variants such as VRPTW and VRPL, where a useful modification must improve search behavior while still respecting time-window feasibility or route-length limits.
In contrast, by co-evolving the LLM with HGS-compatible modifications, EvoHGS achieves better performance across most VRP variants.\footnote{Statistical significance tests are provided in $\S$~\ref{app:additional-seen-tests}.}


\begin{table*}[t]
\centering
\vspace{-8pt} 
\caption{\textbf{Zero-shot generalization on unseen VRP variants.}
Six representative variants, ordered by number of constraints (from the ten unseen variants in Table~\ref{tab:zero_shot_full}).
Notation follows Table~\ref{tab:vrp_benchmark_six_variants}.}
\label{tab:zero_shot}
\scriptsize
\setlength{\tabcolsep}{2.2pt}
\renewcommand{\arraystretch}{1.0}
\newcommand{\zv}[1]{%
  \rotatebox[origin=c]{90}{\scalebox{0.8}{\textnormal{\footnotesize #1}}}%
}

\begin{adjustbox}{width=\textwidth}
\begin{tabular}{
c
c cc cc cc
@{\hspace{12pt}}
c cc cc cc
}
\toprule
\textbf{Method}
& \textbf{Variant}
& \multicolumn{2}{c}{$n=100$}
& \multicolumn{2}{c}{$n=500$}
& \multicolumn{2}{c}{$n=1000$}
& \textbf{Variant}
& \multicolumn{2}{c}{$n=100$}
& \multicolumn{2}{c}{$n=500$}
& \multicolumn{2}{c}{$n=1000$} \\
\cmidrule(lr){3-4}\cmidrule(lr){5-6}\cmidrule(lr){7-8}
\cmidrule(lr){10-11}\cmidrule(lr){12-13}\cmidrule(lr){14-15}
&
& \textbf{Obj.} & \textbf{Gap$\downarrow$}
& \textbf{Obj.} & \textbf{Gap$\downarrow$}
& \textbf{Obj.} & \textbf{Gap$\downarrow$}
&
& \textbf{Obj.} & \textbf{Gap$\downarrow$}
& \textbf{Obj.} & \textbf{Gap$\downarrow$}
& \textbf{Obj.} & \textbf{Gap$\downarrow$} \\
\midrule

HGS-PyVRP
& \multirow{6}{*}{\zv{OVRPB}}
& 10.405 & $*$ & 25.797 & $*$ & 36.935 & $*$
& \multirow{6}{*}{\zv{OVRPL}}
& 9.779 & $*$ & 23.289 & $*$ & 32.925 & $*$ \\
OR-Tools$^{\#}$
&
& 10.528 & 1.182 & 27.946 & 8.330 & 40.665 & 10.099
&
& 9.993 & 2.188 & 25.768 & 10.645 & 37.483 & 13.844 \\
POMO
&
& 12.571 & 20.814 & 36.001 & 39.555 & 58.927 & 59.542
&
& 10.220 & 4.512 & 27.360 & 17.481 & 47.531 & 44.361 \\
MVMoE
&
& 12.621 & 21.298 & 41.048 & 59.120 & 104.156 & 181.999
&
& 10.191 & 4.213 & 31.368 & 34.690 & 83.098 & 152.384 \\
ReEvo
&
& 10.406 & 0.010 & 25.874 & 0.299 & 37.087 & 0.411
&
& 9.787 & 0.077 & 23.337 & 0.206 & 33.061 & \textbf{0.414} \\
\textbf{EvoHGS}
&
& 10.403 & \underline{\textbf{-0.019}} & 25.799 & \textbf{0.008} & 36.951 & \textbf{0.044}
&
& 9.776 & \underline{\textbf{-0.032}} & 23.295 & \textbf{0.025} & 33.077 & 0.463 \\

\midrule[0.3pt]
\addlinespace[1pt]

HGS-PyVRP
& \multirow{6}{*}{\zv{VRPLTW}}
& 25.076 & $*$ & 92.931 & $*$ & 178.989 & $*$
& \multirow{6}{*}{\zv{OVRPLTW}}
& 14.203 & $*$ & 51.067 & $*$ & 88.828 & $*$ \\
OR-Tools$^{\#}$
&
& 26.429 & 5.396 & 98.819 & 6.336 & 189.466 & 5.853
&
& 14.669 & 3.281 & 54.278 & 6.288 & 93.516 & 5.278 \\
POMO
&
& 26.150 & 4.282 & 115.650 & 24.448 & 240.991 & 34.640
&
& 15.089 & 6.239 & 68.663 & 34.456 & 143.316 & 61.341 \\
MVMoE
&
& 26.090 & 4.043 & 116.660 & 25.534 & 259.759 & 45.126
&
& 15.018 & 5.739 & 74.790 & 46.455 & 185.088 & 108.367 \\
ReEvo
&
& 25.101 & 0.099 & 93.162 & 0.249 & 179.491 & 0.281
&
& 14.206 & 0.020 & 51.255 & 0.368 & 89.092 & 0.297 \\
\textbf{EvoHGS}
&
& 25.065 & \underline{\textbf{-0.046}} & 92.773 & \underline{\textbf{-0.170}} & 178.998 & \textbf{0.005}
&
& 14.191 & \underline{\textbf{-0.085}} & 50.990 & \underline{\textbf{-0.150}} & 88.667 & \underline{\textbf{-0.181}} \\

\midrule[0.3pt]
\addlinespace[1pt]

HGS-PyVRP
& \multirow{6}{*}{\zv{VRPBLTW}}
& 27.499 & $*$ & 102.475 & $*$ & 196.410 & $*$
& \multirow{6}{*}{\zv{OVRPBLTW}}
& 15.760 & $*$ & 54.231 & $*$ & 97.088 & $*$ \\
OR-Tools$^{\#}$
&
& 28.802 & 4.738 & 109.914 & 7.259 & 207.133 & 5.459
&
& 16.158 & 2.525 & 57.554 & 6.127 & 101.766 & 4.818 \\
POMO
&
& 31.587 & 14.867 & 139.492 & 36.122 & 288.241 & 46.755
&
& 18.197 & 15.462 & 78.738 & 45.190 & 161.601 & 66.447 \\
MVMoE
&
& 31.595 & 14.896 & 140.898 & 37.495 & 310.670 & 58.174
&
& 18.128 & 15.026 & 85.590 & 57.825 & 207.802 & 114.035 \\
ReEvo
&
& 27.509 & 0.035 & 102.835 & 0.351 & 196.790 & 0.193
&
& 15.760 & \underline{-0.001} & 54.381 & 0.276 & 97.353 & 0.273 \\
\textbf{EvoHGS}
&
& 27.450 & \underline{\textbf{-0.177}} & 102.344 & \underline{\textbf{-0.128}} & 196.134 & \underline{\textbf{-0.140}}
&
& 15.759 & \underline{\textbf{-0.007}} & 54.087 & \underline{\textbf{-0.265}} & 96.709 & \underline{\textbf{-0.391}} \\

\bottomrule
\end{tabular}
\end{adjustbox}

\vspace{0.5pt}
\footnotesize{
\textit{Note}: OR-Tools$^{\#}$ uses a 300\,s time limit.
}
\vspace{-6pt}
\end{table*}
\vspace{-4pt}

\textbf{Ablation study.}
The left panel of Figure~\ref{fig:ablation_combined} ablates the main components of EvoHGS on CVRP instances, reporting the best of three runs per configuration (means and paired test statistics are in $\S$~\ref{app:additional-ablation}). 
The comparison shows that a stronger base LLM does not automatically yield better HGS modifications. 
Although GPT-5-nano outperforms the base Qwen3-8B model without SFT, a substantial number of its generated candidates fail to compile, wasting a large portion of the evaluation budget on invalid outputs.
With SFT, the much smaller Qwen3-8B raises its compilable rate from 25.1\% to 85.3\% and attains a better performance than GPT-5-nano, indicating that modifying a mature solver such as HGS first requires the model to learn the expected code structure, interface conventions, and implementation constraints, which general-purpose pretraining alone does not provide.
SFT provides this essential solver compatibility and establishes a reliable initialization for subsequent optimization. Building on this foundation, GRPO further leverages feedback from complete HGS evaluations to refine the policy toward high-performing modifications, delivering the best gap and highest compilable rate; it alone yields a statistically significant performance improvement ($p=0.049$; $\S$~\ref{app:additional-ablation}), confirming the value of RL-based LLM co-evolution.

\subsection{Zero-shot Generalization across VRP Variants}
\label{sec5_2:unseen}

We further evaluate EvoHGS on ten unseen VRP variants that recombine the constraints of the seen ones~(listed in Table~\ref{tab:zero_shot_full}).
The setting is strictly zero-shot: the same evolved operator is applied as-is, without any further search, fine-tuning, or in-context adaptation.
Table~\ref{tab:zero_shot} reports on six representative variants; the comprehensive results for all ten evaluated variants are detailed in $\S$~\ref{app:zero_shot_results}.
EvoHGS outperforms HGS-PyVRP across all ten unseen variants at $n=100$, providing evidence of zero-shot generalization beyond the evolutionary training distribution. On larger instances, EvoHGS remains competitive. Overall, EvoHGS yields the lowest gaps across nearly all configurations. It significantly outperforms ReEvo, whose operators are worse than HGS-PyVRP in most unseen settings, suggesting a trade-off between variant-specific optimization and zero-shot transfer. OR-Tools and NCO fail to remain competitive in this setting.
Since HGS-PyVRP is a mature, extensively tuned solver, the improvements are small in magnitude, yet statistically significant overall.\footnote{Significance tests are reported in $\S$~\ref{app:stat_sig_pooled} and Table~\ref{tab:zero_shot_combined_re}.}
Finally, the ablation in $\S$~\ref{app:rebuttal_zero_shot} suggests that SFT is the primary contributor to this zero-shot transferability.

%

\section{Conclusion} 
\label{sec:conclusion}

We introduced \textbf{EvoHGS}, an LLM-guided evolutionary framework for automatically improving Hybrid Genetic Search across the VRP family by tightly coupling algorithmic discovery with language model adaptation.
EvoHGS is capable of co-evolving (1) a pool of HGS operator modifications that are progressively refined through evolutionary search and (2) an LLM that learns via SFT and RL from solver feedback to generate more effective operators. The generated operators are integrated inside a strong metaheuristic (HGS) solver, thus preserving its overall search structure.
The feedback from full HGS execution is then used to update the LLM, so that subsequent generations follow increasingly promising directions in the operator search space.
Empirically, EvoHGS consistently outperforms the HGS-PyVRP, effectively transferring to unseen variants without additional evolution or fine-tuning. These results suggest that LLM-guided co-evolution offers a practical path toward discovering reusable, transferable improvement patterns for general solvers rather than variant-specific heuristics.
Future work includes jointly evolving more interacting HGS operators and extending \textbf{EvoHGS} to additional components in HGS framework.

\bibliographystyle{iclr2027_conference}
\bibliography{ref}
\newpage
\begingroup
\setlength{\textfloatsep}{10pt plus 2pt minus 2pt}
\setlength{\intextsep}{10pt plus 2pt minus 2pt}
\setlength{\floatsep}{8pt plus 2pt minus 2pt}
\appendix


\section{Extended Related Work on Neural Solvers}
\label{app:related_neural}
Despite extensive prior work~\citep{sun2023difusco,kim2025ant}, neural solvers for VRPs largely fall into two paradigms. \emph{Construction solvers} learn to build solutions from scratch in an autoregressive manner. Attention-based encoder-decoder models~\citep{kool2018attention} formulate routing as sequential decision-making and learn policies via reinforcement learning. Subsequent work improves solver along multiple directions, including multi-start augmentation~\citep{kwon2020pomo,kim2022sym}, cross-task knowledge sharing~\citep{yucombination,qiu2022dimes}, complex constraints~\citep{bi2024learning,bi2026towards}, and generalization across distributions~\citep{fang2024invit,gao2024towards}, scales~\citep{zhou2023towards,luo2025boosting} and constraints~\citep{zhou2024mvmoe,berto2025routefinder}. Meanwhile, \emph{Improvement solvers} start from an initial solution and iteratively refine it via learned operators that mirror classical local search primitives~\citep{shaw1998using,braysy2005vehicle} such as k-opt~\citep{d2020learning,wu2021learning,ma2023learning} and large neighborhood search~\citep{hottung2022neural,hottungneural}. In contrast, EvoHGS does not learn a solver from scratch; instead, it improves an existing high-performance solver, HGS, by modifying its internal behavior via an LLM while preserving its overall structure.

\section{Method Details}
\label{app:method_details}

This appendix details the two methodological components summarized in the main text. Appendix~\ref{app:sft_data} describes the automated pipeline that builds the SFT dataset of $\S$~\ref{sec4:sft}, from training-instance generation and HGS-compatible code evolution to the synthesis of modification ideas and the structure of the training examples. Appendix~\ref{app:prompts} presents the prompt templates from which EvoHGS assembles each query throughout the co-evolution loop in $\S$~\ref{sec4:Co-evo}.

\subsection{SFT Data Construction}
\label{app:sft_data}

This appendix details our automated pipeline for constructing the Supervised Fine-Tuning (SFT) dataset, which teaches the model to map conceptual modifications to executable, HGS-compatible code. Each dataset sample is a prompt--output pair where the prompt specifies the VRP variant and HGS interface constraints, while the target output provides a conceptual idea followed by its C++ implementation. Focusing primarily on the crossover operator, the core challenge is ensuring HGS-compatibility. We address this through a three-stage pipeline: (1) generating VRP training instances as an evaluation testbed, (2) evolving executable code using ReEvo, and (3) extracting the underlying design ideas via LLM-based code analysis.

\paragraph{VRP Training Instance Generation.}
\label{app:sft_instances}
We generate training instances for six representative VRP variants: CVRP, OVRP, VRPB, VRPTW, VRPL, and OVRPTW. These are detailed in Appendix~\ref{app:vrps} and follow the MVMoE~\citep{zhou2024mvmoe} setup. 
For each variant, we create 50 instances at three different scales, specifically 50, 200, and 400 nodes.

\paragraph{HGS-Compatible Code Evolution.}
\label{app:sft_code_evolution}

To generate HGS-compatible crossover implementations, we adapt the ReEvo~\citep{ye2024reevo} framework using Qwen3-14B-Instruct. This specific model is selected to maintain a favorable balance between code-generation quality and computational feasibility, since the evolutionary search requires evaluating thousands of iteratively refined candidates. Each generated operator is compiled within the full solver and evaluated on the problem instances detailed in Appendix~\ref{app:sft_instances}. Ultimately, this automated search process yields a comprehensive dataset comprising 14,400 training and 2,700 validation examples across six representative VRP tasks (specifically, 2,400 training and 450 validation examples per task).

\paragraph{Prompt Used for CVRP-HGS.}
\label{app:prompt-cvrp-hgs}

Using CVRP as a representative example, we structure our prompts based on the ReEvo framework. However, we make one critical modification: instead of generating isolated Python heuristics, we strictly constrain the LLM to output a complete, compilable C++17 source file (\texttt{selective\_route\_exchange.cpp}) that directly implements PyVRP's selective route exchange (SREX) operator.


\textbf{Task Description:} This component assigns the LLM the role of an optimization expert and defines the core objective.
\begin{lstlisting}[style=promptstyle]
[Problem Setting & Task]
# ROLE: Expert C++ Optimization Engineer for Vehicle Routing Problems

You are a senior C++ optimization engineer with expertise in algorithmic 
optimization, particularly for Vehicle Routing Problems (VRP). Your task 
is to analyze and improve the `selective_route_exchange.cpp' file's crossover algorithm.

## TASK OVERVIEW
You are given the file `selective_route_exchange.cpp' (full listing 
below). Your task is to modify this crossover algorithm to create 
children with smaller cost while keeping the interface intact.

## CONSTRAINTS
Vehicle capacity must remain feasible, and each route starts and ends at the depot.

## OPERATION 
Identify a specific logic seed within the following algorithm and perform one 
small, reliable modification to it. Preserve the parent algorithm's main 
control-flow invariant. Do not add new unbounded `while' / retry loops.
\end{lstlisting}

\textbf{Exported Signature:} This block strictly defines the C++ interface that must remain untouched throughout the evolution.
\begin{lstlisting}[style=promptstyle]
[Exported Signature to Preserve]
// Exact exported signature to preserve. Do not rename it or add parameters.
pyvrp::Solution pyvrp::crossover::selectiveRouteExchange(
    std::pair<Solution const *, Solution const *> const &parents,
    ProblemData const &data,
    CostEvaluator const &costEvaluator,
    std::pair<size_t, size_t> const &startIndices,
    size_t const numMovedRoutes)
\end{lstlisting}

\textbf{External Knowledge and Hard Constraints:} This section imposes rigid rules on output formatting, evaluation metrics, and verifiable API usage.
\begin{lstlisting}[style=promptstyle]
[External Knowledge and Hard Constraints]
## DOMAIN KNOWLEDGE: CROSSOVER OPERATIONS

The Selective Route Exchange (SREX)is a crossover operation for the Vehicle 
Routing Problem Family. The algorithm:
1. Selects routes from two parent solutions
2. Exchanges these routes to create offspring
3. Aims to preserve beneficial route structures while creating new combinations

### Key Optimization Areas to Consider:
- Route selection strategy (which routes to exchange)
- Client-to-route assignment decisions
- Proximity/distance calculations between routes or clients
- Handling of task specific constraints
- Diversity generation in offspring solutions

## Essential Fields and Methods for SREX

**ProblemData Key Methods:**
- `centroid()' - Returns `std::pair<Coordinate, Coordinate>' center of all client locations
- `numLocations()' - Returns `size_t' total number of locations (depots + clients)

**Solution Key Methods:**
- `numRoutes()' - Returns `size_t' number of routes in the solution
- `routes()' - Returns `std::vector<Route> const &'

**Route Key Methods:**
- `centroid()' - Returns `std::pair<Coordinate, Coordinate>' center of route's client locations
- `vehicleType()' - Returns `VehicleType' (`size_t') vehicle type index
- `begin()' / `end()' - Iterator support for visiting clients in route
- `size()' - Returns `size_t' number of clients in route
- `visits()' - Returns the route visits as a client list

**Route Construction:**
- `Route(data, visits, vehicleType)' - Constructor taking `std::vector<Client>' visits and vehicle type

**Cost Evaluation:**
- `costEvaluator.penalisedCost(solution)' - Returns the penalised objective used to compare offspring solutions

**Selection and Offspring Structure Used by SREX:**
- `parents' - Passed as `std::pair<Solution const *, Solution const *>'
- `startIndices' - Passed as `std::pair<size_t, size_t>'
- `numMovedRoutes' - Passed as `size_t'
- `selectiveRouteExchange(...)' - Returns one `Solution' offspring

## HARD RULES (Mandatory Verification Checklist)

1. Keep the function signature and namespace exactly the same:
   `pyvrp::crossover::selectiveRouteExchange(...)'

2. The file must still compile under the current project build flags 
   with the current `#include' lines.
   You may NOT remove `#include' directives.
   Treat compiler warnings as build-breaking: do not introduce unused 
   variables, unused parameters, or other warning-level issues.

3. Do not change any public headers, class interfaces, or external 
   behaviour except for the improved offspring quality.

4. DO NOT fabricate or use non-existent or unmentioned attributes or methods.
   Verify every method you use exists in the provided code or parent implementations.
   In particular, do not invent APIs like `data.client(...)', `data.clients(...)',
   `route.visits()', or new helper methods that are not in the provided code.

5. Wrap the code you output in fenced code blocks using ```cpp and '''.
\end{lstlisting}

\paragraph{Evolutionary Search Prompts.}
Rather than redundantly listing the templates for each evolutionary step (Population Initialization, Short-Term Reflection, Crossover, and Elitist Mutation), we summarize our core adaptation: the fundamental shift from isolated Python snippets to full-file C++17 generation. Across all prompts, the LLM must process, compare, and output complete source files. For instance, the initialization seed is explicitly the \textbf{original, unmodified baseline} \texttt{selective\_route\_exchange.cpp} file. Consequently, during crossover and mutation, rather than generating partial patches, the LLM is strictly instructed to physically integrate textual reflection hints into a newly generated, fully compliant C++17 file enclosed in \verb|```cpp ... '''|.

\paragraph{Modification Idea Synthesis.}
\label{app:idea_synthesis}

While the adapted ReEvo framework discovers high-performing C++ implementations, the raw code lacks the design rationale required for an \textbf{idea-driven evolutionary loop}. To bridge this gap, we deploy Qwen3-14B-Instruct to reverse-engineer these ideas by systematically comparing each evolved crossover operator against the original HGS baseline. The prompt used for this extraction is designed as follows:

\begin{lstlisting}[style=promptstyle]
Compare the modified C++ implementation against the original baseline below. 
Identify only meaningful semantic or behavioral modifications, ignoring 
formatting, comments, renaming, and trivial refactoring.

Output plain text only. Do not output reasoning, analysis, JSON, markdown, 
bullets, code fences, or <think> tags.

Write one sentence per meaningful modification. Put each modification sentence 
on its own line. Each sentence must be a forward-looking patch instruction in 
imperative mood, starting with a concrete action verb such as Add, Replace, 
Reinitialize, Sort, Filter, Move, Restrict, Compute, or Adjust. Mention the 
concrete changed entity, condition, data structure, operation, or logic block 
immediately after the opening verb.

Do not begin sentences with "The modified code" or "The baseline code". 
Do not use retrospective phrasing such as "The patch added..." or passive 
summaries such as "X is reinitialized". Do not make vague claims such as 
"improves performance" or "improves solution quality".

After the modification list, add one blank line and then one concluding 
paragraph of at most 3 sentences. The concluding paragraph must summarize the 
concrete code area and modification. Its final sentence must begin with 
exactly one of: Thus, Therefore, In summary, and must state the concrete code 
modification. Do not write anything after that final sentence.

Baseline code:
```cpp
{original_code}
'''

Modified code:
```cpp
{modified_code}
'''
\end{lstlisting}

\paragraph{Structuring the Training Examples.}
\label{app:sft_pair_construction}

With the modification ideas successfully extracted, we assemble the instruction-tuning pairs for the SFT dataset $\pazocal{D}_{\text{SFT}}$. 
%
We structure each training instance using a prompt format. To conserve space and maintain narrative flow, the complete text of these prompt templates is deferred to Appendix~\ref{app:prompts}. The logical structure is defined as follows:
\begin{itemize}[leftmargin=4.5em, labelsep=0.5em, itemsep=4pt]
    \item[\textbf{Input:}] \texttt{[Task Description]} (Listing~\ref{lst:task_prompt}) + 
    \texttt{[Domain Knowledge]} (Listing~\ref{lst:domain_prompt}) + 
    \texttt{[Generation Instructions]} (Listing~\ref{lst:common_instruction_prompt}) + 
    \texttt{[Mechanism Selection (M2)]} (Listing~\ref{lst:m2_prompt})
    
    \item[\textbf{Output:}] \texttt{[Modification Idea]} (derived in $\S$~\ref{app:idea_synthesis}) + 
    \texttt{[Evolved C++ Implementation]} (generated in $\S$~\ref{app:sft_code_evolution})
\end{itemize}

By placing the modification idea in the target output, it requires the LLM to explicitly formulate a logical rationale before writing any code, ensuring that the final C++ implementation is both algorithmically sound and strictly compliant with the HGS framework. Specifically, the seed code used in M2 is consistent with that in $\S$~\ref{app:sft_code_evolution}, both being the original HGS implementation.
\subsection{Prompts Used in EvoHGS}\label{app:prompts}

This appendix details the prompt templates used by EvoHGS to iteratively evolve PyVRP's selective route exchange (SREX) crossover operator. To ensure the LLM generates logically sound and syntactically valid C++ code, each prompt is dynamically assembled from five functional components.

\paragraph{Task Description}
This block sets the initial context. It assigns the LLM the persona of an expert C++ optimization engineer and clearly defines the end goal: to modify the \texttt{selective\_route\_exchange.cpp} algorithm to yield lower-cost routes without violating the specific constraints of the target VRP variant.

\begin{lstlisting}[style=promptstyle, caption={Template of the task description prompt.}, label={lst:task_prompt}]
# ROLE: Expert C++ Optimization Engineer for Vehicle Routing Problems

You are a senior C++ optimization engineer with expertise in algorithmic 
optimization, particularly for Vehicle Routing Problems (VRP). 
Your task is to analyze and improve the `selective_route_exchange.cpp' 
file's crossover operator.

## TASK OVERVIEW
You are given the file `selective_route_exchange.cpp' (full listing below). 
Your task is to modify this crossover algorithm to create children with 
smaller cost while keeping the interface intact.

## CONSTRAINTS
Required route properties:
<variant-specific constraints>
\end{lstlisting}

\begin{table}[htbp]
\centering
\small
\caption{\textbf{Task-specific constraint blocks used in EvoHGS prompts.} Each block specifies the constraints associated with a particular VRP variant and is inserted into the corresponding task description.}
\label{tab:task_constraints}
\setlength{\tabcolsep}{5pt}
\renewcommand{\arraystretch}{1.08}
\begin{tabularx}{\linewidth}{@{}lX@{}}
\toprule
\textbf{VRP variant} & \textbf{Constraint block} \\
\midrule
CVRP & Vehicle capacity must remain feasible, and each route starts and ends at the depot. \\
OVRP & Vehicle capacity must remain feasible; routes are open (not required to return to the depot). \\
VRPTW & Vehicle capacity must remain feasible; each customer must be served within its time window. \\
OVRPTW & Vehicle capacity, open-route validity, and customer time windows must all be respected. \\
VRPL & Vehicle capacity must remain feasible; each route must satisfy the maximum route-length constraint. \\
VRPB & Vehicle capacity must remain feasible; linehaul customers must be served before backhaul customers. \\
\bottomrule
\end{tabularx}
\end{table}

\paragraph{Domain Knowledge}
To prevent the LLM from hallucinating non-existent variables or unsupported methods, this block provides a strict, safe API reference. It outlines the essential fields and methods available within the PyVRP framework, grounding the generated code in the actual codebase.

\begin{lstlisting}[style=promptstyle, caption={Template of the domain-knowledge prompt.}, label={lst:domain_prompt}]
## Extra Information
## DOMAIN KNOWLEDGE: CROSSOVER OPERATIONS

The Selective Route Exchange (SREX)is a crossover operation for the Vehicle Routing Problem Family. The algorithm:
1. Selects routes from two parent solutions
2. Exchanges these routes to create offspring
3. Aims to preserve beneficial route structures while creating new combinations

### Key Optimization Areas to Consider:

- Route selection strategy (which routes to exchange)
- Client-to-route assignment decisions
- Proximity/distance calculations between routes or clients
- Handling of task specific constraints
- Diversity generation in offspring solutions

## Essential Fields and Methods for SREX

**ProblemData Key Methods:**
- `centroid()' - Returns `std::pair<Coordinate, Coordinate>' center of all client locations
- `numLocations()' - Returns `size_t' total number of locations (depots + clients)

**Solution Key Methods:**
- `numRoutes()' - Returns `size_t' number of routes in the solution
- `routes()' - Returns `std::vector<Route> const &'

**Route Key Methods:**
- `centroid()' - Returns `std::pair<Coordinate, Coordinate>' center of route's client locations
- `vehicleType()' - Returns `VehicleType' (`size_t') vehicle type index
- `begin()' / `end()' - Iterator support for visiting clients in route
- `size()' - Returns `size_t' number of clients in route
- `visits()' - Returns the route visits as a client list

**Route Construction:**
- `Route(data, visits, vehicleType)' - Constructor taking `std::vector<Client>' visits and vehicle type

**Cost Evaluation:**
- `costEvaluator.penalisedCost(solution)' - Returns the penalised objective used to compare offspring solutions

**Selection and Offspring Structure Used by SREX:**
- `parents' - Passed as `std::pair<Solution const *, Solution const *>'
- `startIndices' - Passed as `std::pair<size_t, size_t>'
- `numMovedRoutes' - Passed as `size_t'
- `selectiveRouteExchange(...)' - Returns one `Solution' offspring
\end{lstlisting}

\paragraph{Generation Instructions}
This is the core of the Chain-of-Thought (CoT) mechanism. It mandates a strict reasoning sequence (analyzing before coding), enforces the exact formatting of the generated modification idea, and imposes hard compilation constraints to ensure structural validity.

\begin{lstlisting}[style=promptstyle, caption={Template of the common generation-instruction prompt.}, label={lst:common_instruction_prompt}]
## THINKING PROCESS REQUIREMENTS

Keep the thinking concise and high density.
Do not write long or repetitive analysis.

1. First, thoroughly analyze the current implementation to understand:
- The algorithm's purpose and workflow
- Key decision points and heuristics
- Performance bottlenecks or optimization opportunities
- Any constraints that must be preserved

2. For your chosen modification:
- Justify why it's likely to improve solution quality
- Verify it maintains the function signature and behavior
- Double-check for compatibility with the rest of the codebase
- Consider edge cases and verify robustness

############################################################
## IDEA FORMAT REQUIREMENTS

Before the final code block, write exactly one short introductory sentence that begins with:
`The idea is:'

In the Idea section:

1. After the introductory sentence, list all meaningful planned modifications as forward-looking patch instructions.
- Put each modification instruction on its own line.
- Start each instruction with a concrete action verb such as `Add', `Replace', `Reinitialize', `Sort', `Filter', `Move', `Restrict', `Compute', or `Adjust'.
- Mention the concrete changed entity, logic block, condition, data structure, or operation immediately after the opening action verb.
- Keep each instruction concise and specific.
- Do not use retrospective phrasing such as "The modified code..." or "The patch added...".
- Do not include formatting-only changes, renaming, comments, or trivial refactoring.
- Keep the entire Idea section concise and high density.

2. Then add one blank line followed by exactly one concluding sentence that summarizes the overall modification.
- The concluding sentence must be the last sentence of the Idea section.
- It must clearly identify the part of the code being changed and the concrete modification.
- The concluding sentence must begin with exactly: `Thus,'
- That concluding sentence must state the concrete code modification.
- Do not write any sentence after it.
- Output the code block immediately after the Idea section.
- Do not insert any extra explanation, verification text, or summary between the Idea section and the code block.

############################################################
## HARD RULES (Mandatory Verification Checklist)

1. Keep the function signature and namespace exactly the same:
   `pyvrp::crossover::selectiveRouteExchange(...)'

2. The file must still compile under the current project build flags with the current `#include' lines.
   You may NOT remove `#include' directives.
   Treat compiler warnings as build-breaking: do not introduce unused variables, unused parameters, or other warning-level issues.

3. Do not change any public headers, class interfaces, or external behaviour except for the improved offspring quality.

4. DO NOT fabricate or use non-existent or unmentioned attributes or methods.
   Verify every method you use exists in the provided code or parent implementations.
   In particular, do not invent APIs like `data.client(...)', `data.clients(...)',
   `route.visits()', or new helper methods that are not in the provided code.

5. Wrap the code you output in fenced code blocks using ```cpp to open and ''' to close.

6. Before finalizing, double-check that your modification:
- Does not introduce new parameters
- Does not change the function's contract
- Is focused on improving solution quality, not runtime
- Is fully compatible with the existing codebase
- Uses only documented methods and attributes
- Would still compile if every newly referenced method were checked against the provided headers
- Does not leave behind unused helper arguments, unused locals, or warning-triggering code paths
- Preserves a valid client partition in the offspring: every client must still appear at most once and no kept client may be silently dropped
- Does not rely on a new unbounded repair/search loop: every new loop must have an explicit finite bound or a strictly improving move that matches the applied state update
- Does not add post-hoc pruning or filtering that "repairs" the offspring by silently deleting clients or depending on emptiness checks outside the existing partition construction

############################################################
## Key considerations for high-quality solutions:
- More efficient route structures (fewer vehicles, shorter routes)
- Better client assignment to routes based on spatial relationships
- Improved handling of the active capacity constraints in this VRP variant
- Preservation of high-quality route segments during crossover
- Better diversity in the generated offspring
\end{lstlisting}

\paragraph{Mechanism Selection}
To drive the evolutionary search, one of three distinct evolutionary mechanisms is dynamically appended to the prompt. As described in~\ref{sec4:evo}, each mechanism steers the LLM toward a different modification strategy.

\begin{lstlisting}[style=promptstyle, caption={E1: Crossover prompt.}, label={lst:e1_prompt}]
## MECHANISM OBJECTIVE: E1

## E1 SELECTION CONTEXT
- Perform Crossover, not code-level splicing.
- Combine the idea from Parent A and Parent B.
- Do not use either parent as the default skeleton with only minor edits.

## PARENT A
{{parent_a_content}}

## PARENT B
{{parent_b_content}}

Generate one new algorithm that integrates both parent ideas into a single 
coherent child. If the two ideas conflict, resolve the conflict explicitly 
while preserving a non-trivial contribution from each parent. The child must 
be meaningfully different from both parents in its decision logic, not just 
in wording, comments, or formatting. Then modify the code according to that 
unified plan.
\end{lstlisting}

\begin{lstlisting}[style=promptstyle, caption={M1: Injection prompt.}, label={lst:m1_prompt}]
## MECHANISM OBJECTIVE: M1

## EXPLORED IDEA BLACKLIST
Exclude the following components that have already been explored:
{{recent_ideas_blacklist}}

You do not need a globally new idea, but the injected component must be 
meaningfully different from these recent idea directions.
\end{lstlisting}

\begin{lstlisting}[style=promptstyle, caption={M2: Modification prompt.}, label={lst:m2_prompt}]
## MECHANISM OBJECTIVE: M2

Identify a specific logic seed within the following algorithm and perform one 
small, reliable modification to it. Preserve the parent algorithm's main 
control-flow invariant. Do not add new unbounded `while` / retry loops.

## ALGORITHM TO MODIFY
{{parent_algorithm_code}}
\end{lstlisting}

\paragraph{Candidate Parent Rendering}
Finally, this block injects the selected parent candidates into the prompt. It provides the LLM with the concrete context—performance metrics, underlying ideas, and current C++ implementations—needed to execute the specified evolutionary mechanism.

\begin{lstlisting}[style=promptstyle, caption={Template of the parent rendering prompt.}, label={lst:parent_rendering}]
## Algorithm k
- Performance: {candidate.performance}
- Idea: {candidate.idea}
- Code:
```cpp
{candidate.code}
'''
\end{lstlisting}

\section{Experimental Setup}\label{app:exp}
This appendix specifies the experimental setup of $\S$~\ref{sec5:exp}: including the VRP variants and their instance generation (Appendix~\ref{app:vrps}), the training problem set and the SFT configuration, the implementation of the co-evolutionary framework (Appendix~\ref{app:exp_rlft}), the statistical testing protocol shared by all significance tests (Appendix~\ref{app:stat_sig}) and the computational cost of operator design (Appendix~\ref{app:additional-wall-clock}).

Following standard practice in automatic heuristic design, all LLM-based experiments are conducted independently three times. Table~\ref{tab:vrp_benchmark_six_variants} reports the mean across the archived runs, with all LLM-based methods evaluated at 1000 HGS iterations; Appendix~\ref{app:full_llm_statistics} reports the corresponding sample standard deviations. Figure~\ref{fig:ablation_combined} reports the best of three runs per configuration. The separately repeated CVRP and OVRP experiments in Appendices~\ref{app:additional-seen-tests} and~\ref{app:pop}, as well as the zero-shot ablations and POP experiments, report the mean and standard deviation over three independent runs at 1000 HGS iterations.
For reproducibility, all HGS-based evaluations use PyVRP version 0.12.2 at commit \texttt{ea0c421}.

\subsection{VRP Variants Considered}
\label{app:vrps}

A vehicle routing problem (VRP) is defined on a graph $\pazocal{G} = (\pazocal{V}, \pazocal{E})$, where $\pazocal{V} = \{v_0, v_1, \ldots, v_n\}$ consists of a depot $v_0$ and customer nodes, and $\pazocal{E}$ represents edges with associated travel costs. A solution is a set of routes that start from the depot and together visit all customers. Let $\pazocal{S}$ denote the set of feasible solutions. The objective is to find
\[
s^* = \arg\min_{s \in \pazocal{S}} f(s),
\]
where $f(s)$ is the total travel cost.
We use the capacitated VRP (CVRP) as the base setting. Each customer $v_i$ has a demand $d_i$, and each vehicle has capacity $Q$. A solution is feasible if every customer is visited exactly once and the total demand assigned to each route does not exceed $Q$.
Following the experimental setup of~\citep{zhou2024mvmoe}, we construct 16 VRP variants by augmenting the CVRP with different combinations of additional constraints, as summarized in Table~\ref{tab:vrp_variants}. The node coordinates are sampled uniformly from the unit square $[0,1]^2$. 

\begin{table}[htbp]
\centering
\small
\renewcommand{\arraystretch}{1.0}
\setlength{\tabcolsep}{3pt}

\caption{\textbf{The 16 VRP variants and their constraints.} Each variant combines capacity (C) with a subset of open route (O), backhaul (B), duration limit (L), and time window (TW).}
\label{tab:vrp_variants}

\begin{tabular*}{\linewidth}{@{\extracolsep{\fill}}lccccc@{\hspace{18pt}}lccccc@{}}
\toprule
Variant & C & O & B & L & TW & Variant & C & O & B & L & TW \\
\cmidrule(lr){1-6}\cmidrule(lr){7-12}
\textbf{CVRP}      & $\checkmark$ &   &   &   & & VRPBL     & $\checkmark$ &   & $\checkmark$ & $\checkmark$ & \\
\textbf{OVRP}      & $\checkmark$ & $\checkmark$ &   &   & & VRPBTW    & $\checkmark$ &   & $\checkmark$ &   & $\checkmark$ \\
\textbf{VRPB}      & $\checkmark$ &   & $\checkmark$ &   & & VRPLTW    & $\checkmark$ &   &   & $\checkmark$ & $\checkmark$ \\
\textbf{VRPL}      & $\checkmark$ &   &   & $\checkmark$ & & OVRPBL    & $\checkmark$ & $\checkmark$ & $\checkmark$ & $\checkmark$ & \\
\textbf{VRPTW}     & $\checkmark$ &   &   &   & $\checkmark$ & OVRPBTW   & $\checkmark$ & $\checkmark$ & $\checkmark$ &   & $\checkmark$ \\
\textbf{OVRPTW}    & $\checkmark$ & $\checkmark$ &   &   & $\checkmark$ & OVRPLTW   & $\checkmark$ & $\checkmark$ &   & $\checkmark$ & $\checkmark$ \\
OVRPB     & $\checkmark$ & $\checkmark$ & $\checkmark$ &   & & VRPBLTW   & $\checkmark$ &   & $\checkmark$ & $\checkmark$ & $\checkmark$ \\
OVRPL     & $\checkmark$ & $\checkmark$ &   & $\checkmark$ & & OVRPBLTW  & $\checkmark$ & $\checkmark$ & $\checkmark$ & $\checkmark$ & $\checkmark$ \\
\bottomrule
\end{tabular*}

\end{table}

We next describe the data-generation procedure for each constraint.
\begin{itemize}
    \item \textbf{Capacity (C):} Following the experimental setup in~\citep{zhou2024mvmoe}, we extend the dataset scale to 500 and 1,000 nodes. The vehicle capacity $Q$ is set to $Q=\{40,50,80,100,100,150\}$ for $n=\{50,100,200,400,500,1000\}$, respectively. For each customer $i$, the linehaul demand $d_i$ is sampled from the integer set $\{1,2,\ldots,9\}$.
    \item \textbf{Open Route (O):} The open-route constraint changes the route structure by allowing each vehicle to finish at any customer node instead of returning to the depot. It is implemented by setting a binary indicator $o=1$, without introducing additional instance data. When combined with other constraints, the feasibility checks are adjusted dynamically:
    \begin{itemize}
        \item With duration limit (L), the route length is computed without the return-to-depot distance.
        \item With time windows (TW), arrival-time calculations omit the depot return segment.
        \item With capacity (C) and backhaul (B), the constraint logic remains unchanged, while the depot return requirement is removed.
    \end{itemize}
    \item \textbf{Backhaul (B):} Customer demands are first sampled from the integer set $\{1, 2, ..., 9\}$. Then, 20\% of customers are randomly selected as backhaul customers, while the remaining customers are treated as linehaul customers. For selected backhaul customers, the sampled demand is used as pickup demand, and their linehaul demand is set to 0. For linehaul customers, the sampled demand is used as delivery demand, and their backhaul demand is set to 0. As a result, each customer has only one type of demand. Routes may contain both linehaul and backhaul customers. \textbf{As in the classical VRPB}, each route must serve all linehaul customers before any backhaul customer, thereby forbidding a transition from a backhaul customer back to a linehaul customer within the same route~\citep{queiroga2020exact}.
    \item \textbf{Duration Limit (L):} Following~\citep{liu2024multi} and~\citep{zhou2024mvmoe}, we set the maximum route length to $L=3$ for each vehicle, which is suitable for instances generated in the unit square and helps maintain route feasibility.
    \item \textbf{Time Window (TW):} Following~\citep{li2021learning} and~\citep{zhou2024mvmoe}, we set the depot time window to $[e_0,l_0]=[0,3]$ and assign a fixed service time $s_i=0.2$ to each customer $v_i$, while the depot has zero service time. For each customer $v_i$, we first sample the time-window center as $\gamma_i \sim \pazocal{U}(e_0+c_{0i},\, l_0-c_{i0}-s_i)$, where $c_{0i}=c_{i0}$ denotes the travel time between the depot $v_0$ and customer $v_i$. We then sample the half-width as $h_i \sim \pazocal{U}\left(\frac{s_i}{2},\, \frac{l_0}{3}\right) = \pazocal{U}(0.1,1)$, and define the customer time window by clipping the interval around $\gamma_i$ to the depot horizon: 
    $[e_i,l_i]
    =
    \left[
    \max(e_0,\gamma_i-h_i),
    \min(l_0,\gamma_i+h_i)
    \right].
    $
\end{itemize}


\subsection{Training Problem Set and Supervised Fine-Tuning}
\paragraph{Training problem set.}
As mentioned in $\S$~\ref{sec5:exp} and following the experimental setup of~\citep{zhou2024mvmoe}, our EvoHGS framework is evolved on six VRP variants: CVRP, OVRP, VRPB, VRPL, VRPTW, and OVRPTW. 
For each variant, we consider three instance scales ($n \in \{100, 500, 1000\}$). Specifically, for $n=100$, we generate 100 instances in total: 50 are reserved for the evolutionary optimization process, while the remaining 50 serve as the test set. For the larger scales ($n=500$ and $n=1000$), 50 instances are generated for each, exclusively used for performance evaluation.

\paragraph{Supervised fine-tuning.}
We perform SFT on the Qwen3-8B base model. To balance computational efficiency with model performance, we utilize QLoRA with bfloat16 precision and a maximum sequence length of 8192 tokens. The LoRA adapter is configured with a rank of 32, an alpha of 64, and a dropout rate of 0.05, applied to the query, key, value, output, gate, up, and down projection layers. 
The model is trained for 2 epochs using the 8-bit paged AdamW optimizer. We use a per-device batch size of 2 with 8 gradient accumulation steps, resulting in an effective batch size of 8. For hyperparameters, we set the learning rate to $1.5 \times 10^{-4}$ with a cosine learning-rate decay schedule and a warmup ratio of 0.03, and use a weight decay of 0.01. Gradients are clipped with a maximum norm of 1.0. We enable gradient checkpointing and TF32, use a random seed of 42, and evaluate the model every 50 optimizer steps.
Empirically, we found the 150-step checkpoint to be a pragmatic balance that retains necessary exploration capabilities. Therefore, we adopted this specific checkpoint as our final SFT model.

\subsection{Implementation Details of the Co-evolutionary Framework}\label{app:exp_rlft}

\paragraph{Choice of the Evolution Target.}
\label{app:srex_choice}
We evolve PyVRP's default selective route exchange (SREX) crossover because crossover is a key component of HGS and SREX has received substantial attention from human experts. Since its introduction~\citep{nagata2010memetic}, SREX has been repeatedly refined~\citep{blocho2017lcs}, and it remains in modern high-performance HGS implementations~\citep{kool2022hybrid}. Recent automatic algorithm design work independently chose SREX as its optimization target~\citep{zhu2026rfthgs}. PyVRP provides SREX as a replaceable module, so all other HGS components remain fixed during evolution~\citep{wouda2024pyvrp}. SREX therefore offers a stringent test of whether EvoHGS can still improve a mature operator after extensive expert optimization. Population management, which leaves more room for improvement, is evolved in $\S$~\ref{app:pop}.

\paragraph{Hyperparameters and Setup.}
The EvoHGS framework operates with a standardized set of hyperparameter configurations, which can be grouped into three core phases:
\begin{itemize}
    \item \textbf{LLM Generation:} We sample $K=8$ candidates per prompt using a temperature of 0.8, top-$p$ of 0.95, and a maximum generation length of 8192 tokens.
    \item \textbf{Evolutionary Search:} The candidate pool maintains a target size of $L_p=8$. The patience threshold for triggering a collapse is set to $T_p=10$. Evolutionary mechanisms are sampled with probabilities of 0.25 (\textbf{E1}), 0.35 (\textbf{M1}), and 0.40 (\textbf{M2}). Each feasible candidate is evaluated for 1000 HGS iterations to obtain its objective performance.
    \item \textbf{RL Optimization:} For the reward function (Eq.~\ref{eq:reward}), the scaling parameters are empirically set to $\alpha = 0.2$ and $\beta = 0.2$. Discrete penalties for invalid candidates are strictly assigned as $\psi = -1.0$ (format failure), $-0.9$ (compilation failure), $-0.8$ (runtime failure), and $-0.5$ (plagiarism). The policy is updated via QLoRA (bfloat16 precision) with a learning rate of $5 \times 10^{-5}$ and a PPO clipping range of 0.2, implemented using the open-source \texttt{veRL} framework~\citep{sheng2025hybridflow}.
\end{itemize}

\paragraph{AST-Based Duplicate Filtering.}
To prevent the solver from wasting computational resources on trivial syntactic variations, we implement a strict deduplication pipeline inspired by tree-based code clone detection~\citep{jiang2007deckard}. 
First, each generated C++ file is parsed by Clang (C++20) into a JSON-formatted abstract syntax tree (AST), isolating only complete function definitions. Next, we normalize these trees to capture true semantics: we strip comments and source locations, apply deterministic $\alpha$-renaming to standardize variable names, replace concrete literals with generic tokens, and resolve implicit type conversions. Finally, the normalized ASTs are serialized into canonical JSON strings. Any candidate whose structural similarity reaches a threshold of $\rho = 0.95$ with an existing pool member or the original HGS baseline is penalized or discarded. 

\paragraph{Pool Resilience and Recovery.}
\label{app:pool_recovery}
To prevent search stagnation, we implement a \textbf{probabilistic collapse} mechanism driven by $n_{\text{nb}}$, the count of rounds without a new global best. Once $n_{\text{nb}}$ reaches a threshold $T_p$, a pool collapse is triggered with probability $P_{\text{collapse}} = \max(0, \min(1, \frac{n_{\text{nb}} - T_p + 1}{T_p}))$. During collapse, the pool is reset to contain only the current \textbf{global best} and the \textbf{original seed}. The system then enters a recovery phase where new feasible candidates are generated via \textbf{M2} and injected until the target size $L_p$ is restored. Figure~\ref{fig:operator_trajectory} marks the five pool resets of a representative CVRP run. Consistent with the trigger condition, all resets fall on plateaus of the best-so-far curve: none occurs during the rapid early progress up to query 149, two occur before the next improvement at query 373, and three before the one at query 884. Each later improvement follows a reset: the new best at query 373 appears shortly after the second reset, and the final improvements at queries 884 and 996 follow the last reset. Because the pool retains the global best, a reset discards no progress and only replaces stagnant members with fresh \textbf{M2} candidates. A single run cannot isolate the causal effect of resets, but this pattern indicates that they restore exploration during stagnation at no cost to the best operator found.

\paragraph{GRPO Advantage Normalization.}
During the RL phase, we stabilize the learning process to ensure the model updates consistently, regardless of the absolute scale of the routing improvements. For each rollout group of $K$ candidates generated from the same prompt, we compute the normalized advantage $A_i$ based on their raw rewards $\{r_i\}_{i=1}^{K}$:
\begin{equation}
A_i = 
\begin{cases} 
\dfrac{r_i - \bar{r}}{\sigma_r}, & \text{if } \sigma_r > 10^{-12} \\
0, & \text{otherwise}
\end{cases}
\end{equation}
where $\bar{r}$ and $\sigma_r$ denote the mean and standard deviation of the group's rewards. 


\paragraph{Ablation setup.}
For the API-based ablation study, GPT-5-nano is queried via an OpenAI-compatible API using the identical sampling configuration.

\subsection{Statistical Testing Protocol}
\label{app:stat_sig}
This subsection introduces the statistical test used throughout the paper. Since the gaps to HGS-PyVRP are small, we test whether an observed improvement is systematic rather than an artifact of instance-level variation. Two methods are always compared on the same instances, so the comparison is paired: for each instance $i$, we compute the difference $d_i = \operatorname{Obj}_{\text{comparator},i} - \operatorname{Obj}_{\text{method},i}$, where $d_i > 0$ indicates a lower (better) objective for the method. Unless stated otherwise, we conduct a one-sided paired Wilcoxon signed-rank test on the $d_i$, which does not assume normally distributed differences. The null hypothesis asserts that the distribution of $d_i$ has no positive location shift relative to zero (i.e., the method does not systematically improve upon its comparator), while the alternative hypothesis is that the location of $d_i$ is greater than zero. Thus, smaller $p$-values provide stronger evidence that the method tends to achieve lower objective values on the matched instances. We report the standardized test statistic $z$ and the $p$-value; $^{*}$ and $^{**}$ denote $p<0.05$ and $p<0.01$, and all $p$-values are reported unadjusted and interpreted on a per-comparison basis. Appendix~\ref{app:stat_sig_pooled} reports the pooled instance-level comparison on the ten unseen variants and Appendix~\ref{app:additional-seen-tests} the per-task paired comparisons on the seen CVRP and OVRP tasks; the tests embedded in Tables~\ref{tab:additional-ablation}, \ref{tab:zero_shot_combined_re}, \ref{tab:cvrplib_snippet_tests}, and \ref{tab:pop-comparison} follow the same protocol.

\subsection{Computational Cost}
\label{app:additional-wall-clock}
Table~\ref{tab:wall_clock} reports end-to-end design-search times on CVRP at $n=100$. These methods have different computational cost profiles: OpenEvolve and ReEvo use hosted GPT-5-nano without task-specific training, whereas EvoHGS uses a local Qwen3-8B that additionally requires a one-time SFT of about 8 hours on one NVIDIA RTX A6000; this cost is excluded from the search time, so a lower recurring search time does not imply a lower total cost for a single campaign. The EvoHGS search is dominated by rollout generation (about 3 hours 30 minutes), followed by GRPO updates (about 2 hours) and candidate evaluation (about 50 minutes), whereas ReEvo spends about 4 hours 55 minutes on LLM requests and reflection and about 2 hours 35 minutes on candidate compilation and evaluation. After design, the selected operator is compiled into HGS, and solving new instances requires no LLM inference or model updates.

\begin{table}[htbp]
\centering
\footnotesize
\setlength{\tabcolsep}{8pt}
\renewcommand{\arraystretch}{1.05}
\caption{\textbf{End-to-end operator-design cost on CVRP at $n=100$.} Times are averaged over three independent runs of 1,000 LLM queries each.}
\label{tab:wall_clock}
\begin{tabular}{@{}lccc@{}}
\toprule
Method & LLM & One-time SFT & Search time (hh:mm) \\
\midrule
OpenEvolve & GPT-5-nano (hosted) & --- & 30:45 \\
ReEvo & GPT-5-nano (hosted) & --- & 07:30 \\
EvoHGS & Qwen3-8B (local) & $\approx$ 8 h & \textbf{06:50} \\
\bottomrule
\end{tabular}
\par\smallskip
{\raggedright\footnotesize
Search time is the recurring per-campaign cost and excludes the one-time SFT. Including SFT, the first EvoHGS campaign costs about 14 hours 50 minutes, while later campaigns reuse the same fine-tuned model. A dash indicates that the method requires no task-specific training. Times were measured on the hardware reported in $\S$~\ref{sec5:exp} and are not normalized across differing accelerators.
\par}
\end{table}

\FloatBarrier

\section{Additional Results on Seen Variants}\label{app5:add_exp}
This appendix complements the results on the six seen variants of $\S$~\ref{sec5_1:seen}. Appendix~\ref{app:full_llm_statistics} reports the run-to-run dispersion behind the main comparison together with paired significance tests, Appendix~\ref{app:additional-ablation} reports means, standard deviations, and statistical tests for the component ablation and compares independent generation with evolutionary search, and Appendix~\ref{app:operator_trajectory} traces how the crossover operator changes over one representative EvoHGS run.

\subsection{Full Statistics and Paired Tests for the Main Comparison}
\label{app:full_llm_statistics}
Table~\ref{tab:llm_statistics} gives the full statistics behind Table~\ref{tab:vrp_benchmark_six_variants}: for each LLM-based method and variant, the mean and sample SD over three independent evolution runs. The SREX operator from each run is evaluated with a fixed seed (seed 0) on 50 test instances per setting under a budget of 1,000 HGS iterations, the same budget as the HGS-PyVRP reference. Because the evaluation seed is fixed across runs, the SD reflects variability across independently evolved operators rather than variability across solver seeds. A zero SD indicates identical aggregate outcomes, not an absence of uncertainty. Gaps are computed from the ratio of aggregate mean objectives rather than by averaging instance-wise gaps.

\begin{table*}[!htbp]
\centering
\caption{\textbf{Full statistics of the LLM-based comparison on six VRP variants.} Objectives and gaps (\%) are means over three independent evolution runs, complementing Table~\ref{tab:vrp_benchmark_six_variants}.}
\label{tab:llm_statistics}
\begingroup
\footnotesize
\setlength{\tabcolsep}{3pt}
\renewcommand{\arraystretch}{1.0}
\newcommand{\llmstat}[2]{#1{\tiny\,\ensuremath{\pm}#2}}
\begin{adjustbox}{max width=\textwidth}
\begin{tabular}[t]{@{}llrrrrrr@{}}
\toprule
Variant & Method & \multicolumn{2}{c}{$n=100$} & \multicolumn{2}{c}{$n=500$} & \multicolumn{2}{c}{$n=1000$} \\
\cmidrule(lr){3-4}\cmidrule(lr){5-6}\cmidrule(lr){7-8}
& & Obj & Gap & Obj & Gap & Obj & Gap \\
\midrule
\multirow{4}{*}{CVRP} & ReEvo & \llmstat{15.781}{0.022} & \llmstat{\underline{-0.025}}{0.141} & \llmstat{37.800}{0.018} & \llmstat{0.151}{0.047} & \llmstat{51.327}{0.013} & \llmstat{\textbf{0.028}}{0.025} \\
 & OpenEvolve & \llmstat{15.805}{0.039} & \llmstat{0.130}{0.250} & \llmstat{37.954}{0.261} & \llmstat{0.559}{0.692} & \llmstat{51.589}{0.434} & \llmstat{0.538}{0.846} \\
 & EvoTune & \llmstat{15.822}{0.010} & \llmstat{0.237}{0.065} & \llmstat{38.006}{0.098} & \llmstat{0.697}{0.259} & \llmstat{51.573}{0.156} & \llmstat{0.507}{0.305} \\
 & EvoHGS & \llmstat{15.760}{0.002} & \llmstat{\underline{\textbf{-0.156}}}{0.013} & \llmstat{37.763}{0.064} & \llmstat{\textbf{0.051}}{0.169} & \llmstat{51.346}{0.031} & \llmstat{0.064}{0.059} \\
\midrule
\multirow{4}{*}{OVRP} & ReEvo & \llmstat{9.995}{0.001} & \llmstat{\underline{-0.095}}{0.012} & \llmstat{23.246}{0.001} & \llmstat{0.146}{0.003} & \llmstat{32.916}{0.001} & \llmstat{0.066}{0.003} \\
 & OpenEvolve & \llmstat{10.001}{0.005} & \llmstat{\underline{-0.028}}{0.052} & \llmstat{23.248}{0.009} & \llmstat{0.152}{0.038} & \llmstat{32.913}{0.015} & \llmstat{\textbf{0.057}}{0.047} \\
 & EvoTune & \llmstat{10.014}{0.012} & \llmstat{0.101}{0.123} & \llmstat{23.299}{0.105} & \llmstat{0.372}{0.453} & \llmstat{33.004}{0.130} & \llmstat{0.334}{0.396} \\
 & EvoHGS & \llmstat{9.992}{0.003} & \llmstat{\underline{\textbf{-0.125}}}{0.027} & \llmstat{23.212}{0.021} & \llmstat{\underline{\textbf{-0.001}}}{0.091} & \llmstat{32.928}{0.021} & \llmstat{0.101}{0.064} \\
\midrule
\multirow{4}{*}{VRPB} & ReEvo & \llmstat{14.304}{0.000} & \llmstat{\underline{-0.071}}{0.001} & \llmstat{33.874}{0.018} & \llmstat{0.123}{0.052} & \llmstat{47.656}{0.049} & \llmstat{0.051}{0.103} \\
 & OpenEvolve & \llmstat{14.315}{0.007} & \llmstat{0.009}{0.051} & \llmstat{33.890}{0.022} & \llmstat{0.168}{0.065} & \llmstat{47.702}{0.033} & \llmstat{0.147}{0.069} \\
 & EvoTune & \llmstat{14.329}{0.010} & \llmstat{0.103}{0.070} & \llmstat{33.933}{0.096} & \llmstat{0.296}{0.284} & \llmstat{47.753}{0.069} & \llmstat{0.254}{0.144} \\
 & EvoHGS & \llmstat{14.299}{0.001} & \llmstat{\underline{\textbf{-0.109}}}{0.009} & \llmstat{33.814}{0.020} & \llmstat{\underline{\textbf{-0.055}}}{0.060} & \llmstat{47.517}{0.019} & \llmstat{\underline{\textbf{-0.240}}}{0.040} \\
\midrule
\multirow{4}{*}{VRPTW} & ReEvo & \llmstat{25.150}{0.004} & \llmstat{\underline{-0.110}}{0.014} & \llmstat{94.502}{0.036} & \llmstat{0.030}{0.038} & \llmstat{182.075}{0.053} & \llmstat{0.001}{0.029} \\
 & OpenEvolve & \llmstat{25.262}{0.158} & \llmstat{0.335}{0.628} & \llmstat{95.044}{0.858} & \llmstat{0.603}{0.908} & \llmstat{182.965}{1.164} & \llmstat{0.490}{0.639} \\
 & EvoTune & \llmstat{25.201}{0.017} & \llmstat{0.092}{0.068} & \llmstat{94.733}{0.146} & \llmstat{0.274}{0.154} & \llmstat{182.389}{0.229} & \llmstat{0.174}{0.126} \\
 & EvoHGS & \llmstat{25.126}{0.008} & \llmstat{\underline{\textbf{-0.207}}}{0.033} & \llmstat{94.433}{0.065} & \llmstat{\underline{\textbf{-0.044}}}{0.069} & \llmstat{181.880}{0.067} & \llmstat{\underline{\textbf{-0.106}}}{0.037} \\
\midrule
\multirow{4}{*}{VRPL} & ReEvo & \llmstat{15.712}{0.000} & \llmstat{0.107}{0.002} & \llmstat{37.154}{0.004} & \llmstat{0.293}{0.011} & \llmstat{50.576}{0.005} & \llmstat{0.259}{0.010} \\
 & OpenEvolve & \llmstat{15.720}{0.048} & \llmstat{0.162}{0.305} & \llmstat{37.216}{0.251} & \llmstat{0.461}{0.678} & \llmstat{50.701}{0.440} & \llmstat{0.508}{0.872} \\
 & EvoTune & \llmstat{15.704}{0.013} & \llmstat{0.055}{0.082} & \llmstat{37.092}{0.029} & \llmstat{0.127}{0.079} & \llmstat{50.482}{0.002} & \llmstat{\textbf{0.074}}{0.004} \\
 & EvoHGS & \llmstat{15.672}{0.005} & \llmstat{\underline{\textbf{-0.143}}}{0.032} & \llmstat{37.041}{0.040} & \llmstat{\underline{\textbf{-0.010}}}{0.107} & \llmstat{50.487}{0.037} & \llmstat{0.083}{0.073} \\
\midrule
\multirow{4}{*}{OVRPTW} & ReEvo & \llmstat{14.069}{0.000} & \llmstat{\underline{\textbf{-0.163}}}{0.002} & \llmstat{48.571}{0.009} & \llmstat{0.102}{0.018} & \llmstat{84.341}{0.013} & \llmstat{0.032}{0.015} \\
 & OpenEvolve & \llmstat{14.114}{0.052} & \llmstat{0.151}{0.372} & \llmstat{49.034}{0.611} & \llmstat{1.056}{1.258} & \llmstat{85.078}{0.906} & \llmstat{0.907}{1.075} \\
 & EvoTune & \llmstat{14.096}{0.007} & \llmstat{0.022}{0.047} & \llmstat{48.713}{0.081} & \llmstat{0.395}{0.167} & \llmstat{84.617}{0.080} & \llmstat{0.360}{0.095} \\
 & EvoHGS & \llmstat{14.071}{0.004} & \llmstat{\underline{-0.151}}{0.028} & \llmstat{48.467}{0.066} & \llmstat{\underline{\textbf{-0.113}}}{0.137} & \llmstat{84.076}{0.091} & \llmstat{\underline{\textbf{-0.282}}}{0.108} \\
\bottomrule
\end{tabular}
\end{adjustbox}
\par\smallskip
{\raggedright\footnotesize
Each entry reports the mean with the sample SD in smaller type to its right; a zero SD denotes identical observed aggregate results.
Gaps (\%) are relative to HGS-PyVRP; lower is better.
The lowest mean gap in each column is in bold, and negative gaps, i.e., improvements over HGS-PyVRP, are underlined.
\par}
\endgroup
\end{table*}
\paragraph{Paired comparisons on seen tasks.}
\label{app:additional-seen-tests}
Table~\ref{tab:additional-seen-tests} adds paired comparisons for the single-task SREX results on CVRP and OVRP at $n=100$. The mean gaps and SDs are the archived run statistics of Tables~\ref{tab:vrp_benchmark_six_variants} and \ref{tab:llm_statistics}, whereas the tests (Appendix~\ref{app:stat_sig}) are computed on three separately repeated runs. EvoHGS improves significantly over HGS-PyVRP on both tasks, whereas ReEvo does so on neither; against ReEvo, EvoHGS is significant on CVRP and falls marginally short of the $0.05$ threshold on OVRP.

\begin{table}[htbp]
\centering
\footnotesize
\setlength{\tabcolsep}{3pt}
\renewcommand{\arraystretch}{1.0}
\caption{\textbf{Instance-wise paired Wilcoxon comparisons of the single-task SREX operators on CVRP and OVRP at $n=100$.} Each method is tested against HGS-PyVRP (Org), and EvoHGS additionally against ReEvo.}
\label{tab:additional-seen-tests}
\begin{adjustbox}{max width=\linewidth}
\begin{tabular}{lccc}
\toprule
Method
& Mean Gap $\downarrow$
& vs. Org
& vs. ReEvo \\
&
& $(z/p)$
& $(z/p)$ \\
\midrule

\multicolumn{4}{c}{\textbf{CVRP}} \\
\addlinespace[1pt]

ReEvo
& $\underline{-0.025}\,{\scriptstyle \pm 0.141}$
& $-0.246 / 0.597$
& \textemdash \\

EvoHGS
& $\underline{\mathbf{-0.156}}\,{\scriptstyle \pm 0.013}$
& $2.756 / \mathbf{0.003}^{**}$
& $2.360 / \mathbf{0.009}^{**}$ \\

\midrule
\multicolumn{4}{c}{\textbf{OVRP}} \\
\addlinespace[1pt]

ReEvo
& $\underline{-0.095}\,{\scriptstyle \pm 0.012}$
& $0.977 / 0.164$
& \textemdash \\

EvoHGS
& $\underline{\mathbf{-0.125}}\,{\scriptstyle \pm 0.027}$
& $2.637 / \mathbf{0.004}^{**}$
& $1.632 / 0.051$ \\

\bottomrule
\end{tabular}
\end{adjustbox}
\par\smallskip
\footnotesize Gap (\%) is relative to HGS-PyVRP (Org); the lowest mean gap per variant is in bold, and negative gaps are underlined. $z/p$: standardized Wilcoxon signed-rank test statistic and $p$-value; $^{*}p<0.05$, $^{**}p<0.01$. An em dash marks a non-applicable comparison.
\end{table}

\FloatBarrier

\subsection{Component Ablation and Independent Generation}
\label{app:additional-ablation}
Whereas Figure~\ref{fig:ablation_combined} plots the best of three runs per configuration, Table~\ref{tab:additional-ablation} reports the mean and sample SD over the same runs (the full-model runs being the three EvoHGS CVRP runs underlying Table~\ref{tab:vrp_benchmark_six_variants}), together with the paired tests of Appendix~\ref{app:stat_sig} on run-averaged instance-level objectives; each configuration is tested against HGS-PyVRP and against the preceding configuration in its block. In the Qwen3-8B block, each added component lowers the mean gap, but only the improvement from adding GRPO is statistically significant relative to the preceding configuration, while the SFT step is not. In the GPT-5-nano block, embedding generation in evolutionary search lowers the mean gap relative to independent generation, yet neither configuration improves significantly over HGS-PyVRP and the increment itself is not significant, so this comparison does not establish that evolutionary selection alone accounts for the gains of the full framework. 
\rev{The gaps here are those recorded on the evolution instances during the search, whereas Tables~\ref{tab:llm_statistics} and \ref{tab:additional-seen-tests} re-evaluate the selected operators on held-out test instances. The corresponding zero-shot decomposition is reported in Appendix~\ref{app:rebuttal_zero_shot} (Table~\ref{tab:zero_shot_combined_re}).}{Like Tables~\ref{tab:llm_statistics} and \ref{tab:additional-seen-tests}, the gaps here evaluate the final selected operators on held-out test instances. The corresponding zero-shot decomposition is reported in Appendix~\ref{app:rebuttal_zero_shot} (Table~\ref{tab:zero_shot_combined_re}). To track the evolution process, the later Table~\ref{tab:operator_trajectory} and Figure~\ref{fig:operator_trajectory} evaluate intermediate operators on the evolution instances during the search.}

\begin{table}[htbp]
\centering
\footnotesize
\setlength{\tabcolsep}{3pt}
\renewcommand{\arraystretch}{1.0}
\caption{\textbf{Component ablation (Qwen3-8B) and independent-generation comparison (GPT-5-nano) on CVRP.} Mean gap with the sample SD over three runs; each configuration is tested against HGS-PyVRP (Org) and against the preceding configuration in its block.}
\label{tab:additional-ablation}
\begin{adjustbox}{max width=\linewidth}
\begin{tabular}{lccc}
\toprule
Configuration
& Mean Gap $\downarrow$
& vs. Org
& vs. prior configuration \\
&
& $(z/p)$
& $(z/p)$ \\
\midrule

\multicolumn{4}{c}{\textbf{Qwen3-8B: CVRP component ablation}} \\
\addlinespace[1pt]

Evolution
& $\underline{-0.070}\,{\scriptstyle \pm 0.009}$
& $0.951 / 0.171$
& \textemdash \\

SFT + evolution
& $\underline{-0.103}\,{\scriptstyle \pm 0.018}$
& $1.984 / \mathbf{0.024}^{*}$
& $1.211 / 0.113$ \\

SFT + evolution + GRPO
& $\underline{\mathbf{-0.156}}\,{\scriptstyle \pm 0.013}$
& $2.785 / \mathbf{0.003}^{**}$
& $1.656 / \mathbf{0.049}^{*}$ \\

\midrule
\multicolumn{4}{c}{\textbf{GPT-5-nano: independent generation vs. evolution, without SFT}} \\
\addlinespace[1pt]

Independent generation
& $\underline{-0.072}\,{\scriptstyle \pm 0.020}$
& $1.211 / 0.113$
& \textemdash \\

Evolutionary search
& $\underline{\mathbf{-0.099}}\,{\scriptstyle \pm 0.023}$
& $1.308 / 0.095$
& $0.536 / 0.296$ \\

\bottomrule
\end{tabular}
\end{adjustbox}
\par\smallskip
\footnotesize Gap (\%) is relative to HGS-PyVRP (Org); the lowest mean gap in each block is in bold, and negative gaps are underlined. $z/p$: Wilcoxon statistic and $p$-value; $^{*}p<0.05$, $^{**}p<0.01$. An em dash marks a non-applicable comparison.
\end{table}

\subsection{Representative Operator Evolution}
\label{app:operator_trajectory}
Table~\ref{tab:operator_trajectory} and Figure~\ref{fig:operator_trajectory} trace the best-so-far crossover operator of one EvoHGS CVRP run at $n=100$, listing for each representative operator the LLM query at which it was obtained, its gap relative to HGS-PyVRP, its core design idea, and the change from its predecessor. Among the three archived EvoHGS CVRP runs underlying Table~\ref{tab:vrp_benchmark_six_variants}, we show the one whose final operator yields the median improvement over the original HGS-PyVRP, i.e., the run whose final gap relative to the original solver ranks in the middle of the three. The example is therefore representative rather than best-case: of the other two runs, one ends with a larger improvement and one with a smaller improvement, and the EvoHGS curve in Figure~\ref{fig:ablation_combined}, which plots the best of the same three runs, ends at a lower gap. \rev{The gaps are recorded on the evolution instances during the search and are therefore not directly comparable with the test-set entries of Tables~\ref{tab:vrp_benchmark_six_variants} and \ref{tab:llm_statistics}. 
Across the trajectory, the surviving operators converge on three structural rules: pairing routes with compatible vehicle types, keeping paired route sizes balanced, and preserving a plausible route count in the offspring. Later operators also widen the route-pairing window and drop earlier sorting and penalty terms once these stop contributing, so the final operator is simpler than the intermediate ones. The trajectory describes a single run and does not establish that the same design sequence recurs across runs or variants.}
{
Unlike other frameworks, EvoHGS directly generates and optimizes complete operator logic within PyVRP's fixed architecture. Because SFT enables the model to fully understand the solver's structure, it reliably produces valid candidates. This allows EvoHGS to completely redesign the crossover process from scratch, rather than merely applying local patches to original heuristics. The ``Evolution of Operator Design'' column in Table~\ref{tab:operator_trajectory} traces this progression, which ultimately yields a final operator that outperforms PyVRP's original human-designed crossover.
}

\begin{table}[htbp]
\centering
\footnotesize
\setlength{\tabcolsep}{5pt}
\renewcommand{\arraystretch}{1.25}
\caption{\textbf{Representative evolution of the crossover operator during one EvoHGS CVRP run at $n=100$.} Each row presents a best-so-far operator, detailing the query at which it was found, its gap (\%) relative to HGS-PyVRP, and its underlying algorithmic logic. \rev{}{Bold text highlights the design intent shown in Figure~\ref{fig:operator_trajectory}.}}
\label{tab:operator_trajectory}
\begin{tabularx}{\linewidth}{@{}rr>{\raggedright\arraybackslash}X@{}}
\toprule
\multicolumn{1}{@{}c}{Query} & \multicolumn{1}{c}{Gap (\%)} & \multicolumn{1}{c@{}}{\rev{}{Evolution of Operator Design}} \\
\midrule
3 & $\underline{-0.001}$ & Begins by aligning parent routes based on high customer overlap, explicitly favoring combinations that minimize collateral disruption to the rest of the solution. To address unassigned customers after the exchange, it simply \textbf{injects entire missing routes directly from the parent} and subsequently purges any redundant nodes. \\
106 & $\underline{-0.014}$ & Shifts the alignment focus toward \textbf{maximum compositional similarity}. The complete route recovery mechanism is no longer systematic, triggering only under specific conditions. Offspring selection becomes primarily driven by cost; when costs tie, it heavily favors solutions that cover more customers and preserve a higher number of parental edges. \\
136 & $\underline{-0.032}$ & Introduces a spatially aware heuristic, aligning groups based on both \textbf{customer overlap and geographical proximity}. It explores up to two pairing configurations, generating offspring symmetrically from both parents. Interestingly, it entirely abandons the parent route restoration phase, relying strictly on cost evaluation. \\
149 & $\underline{-0.061}$ & Reverts to a strict overlap first matching, using minimal structural divergence to break ties, and restricts the search to a single pairing configuration. It also introduces a conservative elitist safeguard: \textbf{if the original parent strictly outperforms all newly generated crossover candidates, the parent is directly retained}. \\
373 & $\underline{-0.089}$ & Explores a primary matching driven by overlap while holding a low divergence pair as a secondary fallback. The tie breaking logic during offspring selection becomes highly structural: equal cost solutions are separated first by raw customer coverage, and then by the sheer number of \textbf{intact parental routes} they manage to preserve. \\
884 & $\underline{-0.132}$ & Adopts a cascaded multiple criteria pairing strategy that sequentially evaluates customer overlap, minimal collateral impact, and spatial proximity. By \textbf{testing up to three distinct combinations}, it aggressively widens the local search space to output the configuration with the lowest objective cost. \\
996 & $\underline{\mathbf{-0.153}}$ & Focuses fundamentally on minimizing compositional variance between matched routes, keeping one alternative pairing in reserve. While final selection remains anchored in cost reduction, it applies a nuanced tie breaking hierarchy: prioritizing absolute customer coverage first, followed closely by the retention of \textbf{parental edge connections}. \\
\bottomrule
\end{tabularx}
\par\smallskip
{\raggedright\footnotesize
Query denotes the index, among the 1000 LLM queries of the run, at which the representative operator was obtained. Gaps are relative to HGS-PyVRP; more negative values indicate larger improvements. The lowest gap is in bold, and negative gaps, i.e., improvements over HGS-PyVRP, are underlined. Entries come from a single run (the one with the median final improvement over HGS-PyVRP among the three archived runs of Table~\ref{tab:vrp_benchmark_six_variants}), so the gaps are not averaged over repetitions and carry no dispersion estimate.
\par}
\end{table}

\begin{figure}[!htbp]
\centering
\includegraphics[width=0.8\linewidth]{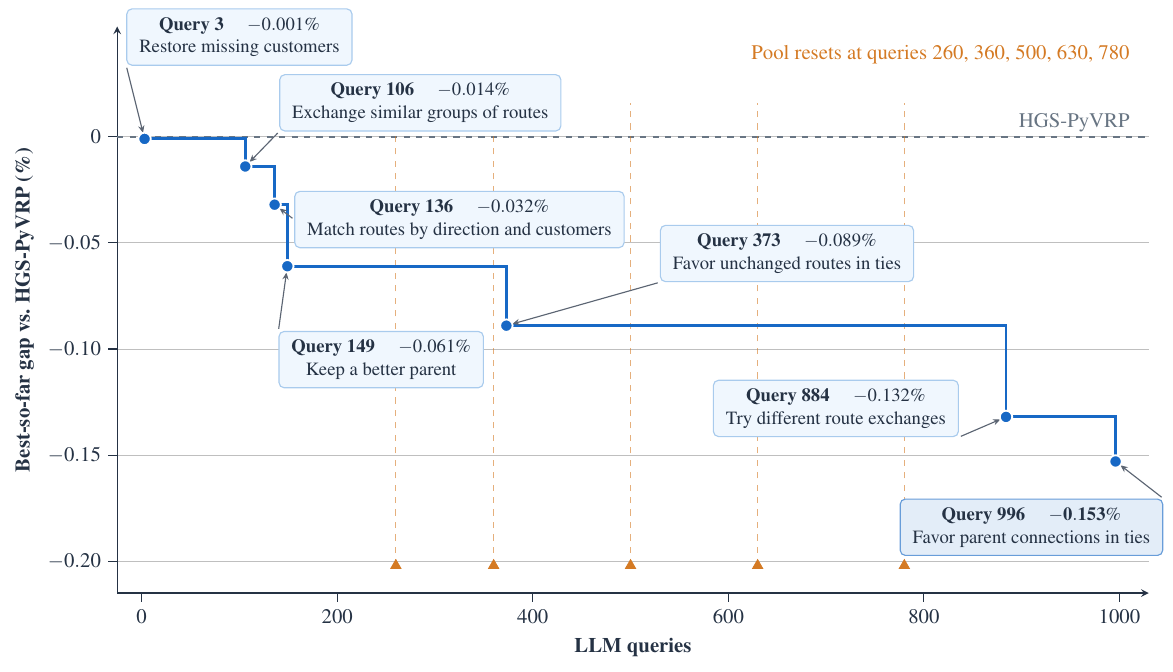}
\caption{\rev{\textbf{Best-so-far gap of the crossover operator over the LLM queries of one EvoHGS CVRP run at $n=100$.} Each blue marker is a representative operator of Table~\ref{tab:operator_trajectory}, labeled with its core idea, query index, and gap (\%) relative to HGS-PyVRP (dashed line); lower is better. Orange triangles mark pool resets (Appendix~\ref{app:pool_recovery}).}{\textbf{Evolution of the crossover operator in one EvoHGS CVRP run at $n=100$.} Each blue marker represents an operator in Table~\ref{tab:operator_trajectory}. Its label summarizes the design intent, query index, and best-so-far gap (\%) relative to HGS-PyVRP (dashed line); lower is better. Orange triangles mark pool resets (Appendix~\ref{app:pool_recovery}).}}
\label{fig:operator_trajectory}
\end{figure}

\FloatBarrier

\section{Additional Results on Zero-Shot Generalization}
\label{app:zero_shot_results}
This appendix complements the zero-shot results in $\S$~\ref{sec5_2:unseen} by providing the full results on all ten unseen variants (Table~\ref{tab:zero_shot_full}), a pooled significance test over these variants, and an ablation that identifies the source of the transfer.

\begin{table*}[!htbp]
\centering
\caption{\textbf{Zero-shot generalization on all ten unseen VRP variants.} Full version of Table~\ref{tab:zero_shot}.
Notation follows Table~\ref{tab:vrp_benchmark_six_variants}.}
\label{tab:zero_shot_full}
\scriptsize
\setlength{\tabcolsep}{2.2pt}
\renewcommand{\arraystretch}{1.0}
\newcommand{\zv}[1]{%
  \rotatebox[origin=c]{90}{\scalebox{0.8}{\textnormal{\footnotesize #1}}}%
}

\begin{adjustbox}{max width=\textwidth}
\begin{tabular}{
c
c cc cc cc
@{\hspace{12pt}}
c cc cc cc
}
\toprule
\textbf{Method}
& \textbf{Variant}
& \multicolumn{2}{c}{$n=100$}
& \multicolumn{2}{c}{$n=500$}
& \multicolumn{2}{c}{$n=1000$}
& \textbf{Variant}
& \multicolumn{2}{c}{$n=100$}
& \multicolumn{2}{c}{$n=500$}
& \multicolumn{2}{c}{$n=1000$} \\
\cmidrule(lr){3-4}\cmidrule(lr){5-6}\cmidrule(lr){7-8}
\cmidrule(lr){10-11}\cmidrule(lr){12-13}\cmidrule(lr){14-15}
&
& \textbf{Obj.} & \textbf{Gap$\downarrow$}
& \textbf{Obj.} & \textbf{Gap$\downarrow$}
& \textbf{Obj.} & \textbf{Gap$\downarrow$}
&
& \textbf{Obj.} & \textbf{Gap$\downarrow$}
& \textbf{Obj.} & \textbf{Gap$\downarrow$}
& \textbf{Obj.} & \textbf{Gap$\downarrow$} \\
\midrule

HGS-PyVRP
& \multirow{6}{*}{\zv{OVRPB}}
& 10.405 & $*$ & 25.797 & $*$ & 36.935 & $*$
& \multirow{6}{*}{\zv{OVRPL}}
& 9.779 & $*$ & 23.289 & $*$ & 32.925 & $*$ \\
OR-Tools$^{\#}$
&
& 10.528 & 1.182 & 27.946 & 8.330 & 40.665 & 10.099
&
& 9.993 & 2.188 & 25.768 & 10.645 & 37.483 & 13.844 \\
POMO
&
& 12.571 & 20.814 & 36.001 & 39.555 & 58.927 & 59.542
&
& 10.220 & 4.512 & 27.360 & 17.481 & 47.531 & 44.361 \\
MVMoE
&
& 12.621 & 21.298 & 41.048 & 59.120 & 104.156 & 181.999
&
& 10.191 & 4.213 & 31.368 & 34.690 & 83.098 & 152.384 \\
ReEvo
&
& 10.406 & 0.010 & 25.874 & 0.299 & 37.087 & 0.411
&
& 9.787 & 0.077 & 23.337 & 0.206 & 33.061 & \textbf{0.414} \\
\textbf{EvoHGS}
&
& 10.403 & \underline{\textbf{-0.019}} & 25.799 & \textbf{0.008} & 36.951 & \textbf{0.044}
&
& 9.776 & \underline{\textbf{-0.032}} & 23.295 & \textbf{0.025} & 33.077 & 0.463 \\

\midrule[0.3pt]
\addlinespace[1pt]

HGS-PyVRP
& \multirow{6}{*}{\zv{VRPBL}}
& 14.499 & $*$ & 33.934 & $*$ & 48.054 & $*$
& \multirow{6}{*}{\zv{VRPBTW}}
& 27.474 & $*$ & 112.945 & $*$ & 191.144 & $*$ \\
OR-Tools$^{\#}$
&
& 14.899 & 2.759 & 37.575 & 10.730 & 53.957 & 12.284
&
& 28.644 & 4.259 & 117.039 & 3.625 & 202.231 & 5.800 \\
POMO
&
& 16.986 & 17.153 & 45.824 & 35.039 & 74.296 & 54.610
&
& 31.587 & 14.971 & 140.662 & 24.540 & 281.385 & 47.211 \\
MVMoE
&
& 16.954 & 16.930 & 48.123 & 41.814 & 108.990 & 126.806
&
& 31.595 & 15.001 & 142.160 & 25.867 & 303.645 & 58.857 \\
ReEvo
&
& 14.503 & 0.026 & 34.085 & 0.445 & 48.262 & 0.433
&
& 27.498 & 0.089 & 113.855 & 0.806 & 191.803 & 0.345 \\
\textbf{EvoHGS}
&
& 14.485 & \underline{\textbf{-0.097}} & 33.982 & \textbf{0.141} & 48.059 & \textbf{0.011}
&
& 27.447 & \underline{\textbf{-0.097}} & 112.747 & \underline{\textbf{-0.175}} & 191.039 & \underline{\textbf{-0.055}} \\

\midrule[0.3pt]
\addlinespace[1pt]

HGS-PyVRP
& \multirow{6}{*}{\zv{VRPLTW}}
& 25.076 & $*$ & 92.931 & $*$ & 178.989 & $*$
& \multirow{6}{*}{\zv{OVRPBL}}
& 10.410 & $*$ & 25.363 & $*$ & 37.044 & $*$ \\
OR-Tools$^{\#}$
&
& 26.429 & 5.396 & 98.819 & 6.336 & 189.466 & 5.853
&
& 10.530 & 1.153 & 27.574 & 8.717 & 40.740 & 9.977 \\
POMO
&
& 26.150 & 4.282 & 115.650 & 24.448 & 240.991 & 34.640
&
& 12.569 & 20.744 & 35.312 & 39.226 & 59.093 & 59.521 \\
MVMoE
&
& 26.090 & 4.043 & 116.660 & 25.534 & 259.759 & 45.126
&
& 12.613 & 21.160 & 40.321 & 58.976 & 101.994 & 175.333 \\
ReEvo
&
& 25.101 & 0.099 & 93.162 & 0.249 & 179.491 & 0.281
&
& 10.408 & \underline{-0.022} & 25.451 & 0.348 & 37.175 & 0.355 \\
\textbf{EvoHGS}
&
& 25.065 & \underline{\textbf{-0.046}} & 92.773 & \underline{\textbf{-0.170}} & 178.998 & \textbf{0.005}
&
& 10.403 & \underline{\textbf{-0.065}} & 25.376 & \textbf{0.050} & 37.053 & \textbf{0.024} \\

\midrule[0.3pt]
\addlinespace[1pt]

HGS-PyVRP
& \multirow{6}{*}{\zv{OVRPBTW}}
& 15.760 & $*$ & 54.565 & $*$ & 97.607 & $*$
& \multirow{6}{*}{\zv{OVRPLTW}}
& 14.203 & $*$ & 51.067 & $*$ & 88.828 & $*$ \\
OR-Tools$^{\#}$
&
& 16.101 & 2.164 & 57.959 & 6.220 & 102.087 & 4.590
&
& 14.669 & 3.281 & 54.278 & 6.288 & 93.516 & 5.278 \\
POMO
&
& 18.197 & 15.462 & 78.912 & 44.620 & 162.067 & 66.040
&
& 15.089 & 6.239 & 68.663 & 34.456 & 143.316 & 61.341 \\
MVMoE
&
& 18.128 & 15.026 & 85.831 & 57.300 & 208.454 & 113.564
&
& 15.018 & 5.739 & 74.790 & 46.455 & 185.088 & 108.367 \\
ReEvo
&
& 15.768 & 0.052 & 54.722 & 0.287 & 97.769 & 0.166
&
& 14.206 & 0.020 & 51.255 & 0.368 & 89.092 & 0.297 \\
\textbf{EvoHGS}
&
& 15.748 & \underline{\textbf{-0.073}} & 54.444 & \underline{\textbf{-0.222}} & 97.134 & \underline{\textbf{-0.485}}
&
& 14.191 & \underline{\textbf{-0.085}} & 50.990 & \underline{\textbf{-0.150}} & 88.667 & \underline{\textbf{-0.181}} \\

\midrule[0.3pt]
\addlinespace[1pt]

HGS-PyVRP
& \multirow{6}{*}{\zv{VRPBLTW}}
& 27.499 & $*$ & 102.475 & $*$ & 196.410 & $*$
& \multirow{6}{*}{\zv{OVRPBLTW}}
& 15.760 & $*$ & 54.231 & $*$ & 97.088 & $*$ \\
OR-Tools$^{\#}$
&
& 28.802 & 4.738 & 109.914 & 7.259 & 207.133 & 5.459
&
& 16.158 & 2.525 & 57.554 & 6.127 & 101.766 & 4.818 \\
POMO
&
& 31.587 & 14.867 & 139.492 & 36.122 & 288.241 & 46.755
&
& 18.197 & 15.462 & 78.738 & 45.190 & 161.601 & 66.447 \\
MVMoE
&
& 31.595 & 14.896 & 140.898 & 37.495 & 310.670 & 58.174
&
& 18.128 & 15.026 & 85.590 & 57.825 & 207.802 & 114.035 \\
ReEvo
&
& 27.509 & 0.035 & 102.835 & 0.351 & 196.790 & 0.193
&
& 15.760 & \underline{-0.001} & 54.381 & 0.276 & 97.353 & 0.273 \\
\textbf{EvoHGS}
&
& 27.450 & \underline{\textbf{-0.177}} & 102.344 & \underline{\textbf{-0.128}} & 196.134 & \underline{\textbf{-0.140}}
&
& 15.759 & \underline{\textbf{-0.007}} & 54.087 & \underline{\textbf{-0.265}} & 96.709 & \underline{\textbf{-0.391}} \\

\bottomrule
\end{tabular}
\end{adjustbox}

\vspace{0.5pt}
\footnotesize{
\textit{Note}: OR-Tools$^{\#}$ uses a 300\,s time limit.
}
\vspace{-4pt}
\end{table*}


\paragraph{Pooled comparison on unseen variants.}
\label{app:stat_sig_pooled}
We first examine whether the zero-shot improvements reported in Table~\ref{tab:zero_shot_full} are systematic when all unseen settings are considered jointly. Pooling the ten unseen variants of $\S$~\ref{sec5_2:unseen} at $n \in \{100,500,1000\}$ with 50 instances each gives 1,500 matched comparisons with HGS-PyVRP. With $\Delta_i = (\operatorname{Obj}_{\text{HGS},i} - \operatorname{Obj}_{\text{EvoHGS},i}) / \operatorname{Obj}_{\text{HGS},i} \times 100$ for instance $i$, where $\Delta_i > 0$ indicates a lower objective for EvoHGS, we apply the test of Appendix~\ref{app:stat_sig} to the $\Delta_i$. The null hypothesis asserts that the distribution of $\Delta_i$ has no positive location shift relative to zero (i.e., EvoHGS does not systematically improve upon HGS-PyVRP), while the alternative hypothesis is that the location of $\Delta_i$ is greater than zero. The test rejects the null hypothesis ($z = 2.778$, $p = 0.003$), but the median $\Delta_i$ is only $0.007\%$: the pooled improvement is statistically significant yet small in magnitude, and it does not establish an improvement for every variant and size. The small magnitude is expected: HGS-PyVRP is a mature, extensively tuned solver whose remaining headroom on these instances is limited, as also noted by RFTHGS~\citep{zhu2026rfthgs}, so the relevant question is whether a zero-shot operator improves it consistently rather than by a large margin, and the pooled test answers this in the affirmative, distinguishing a systematic improvement from run-to-run noise.

\paragraph{Ablation on zero-shot transfer.}
\label{app:rebuttal_zero_shot}
Table~\ref{tab:zero_shot_combined_re} isolates the sources of zero-shot transfer on OVRPB, OVRPBL, and OVRPBLTW, which progressively add backhaul, route-length, and time-window constraints to the seen OVRP setting. Four configurations build on one another: evolutionary search with the base LLM (\textbf{w/o SFT, w/ Evo}); the same search started from the SFT checkpoint (\textbf{w/ SFT, w/ Evo}); and the full method, in which GRPO fine-tune the model on the six seen tasks either independently (\textbf{EvoHGS (single-task)}) or jointly (\textbf{EvoHGS (multi-task)}) from that checkpoint. ReEvo is included for comparison. Entries are means over three independent evolution runs; the single-task and multi-task means at $n=100$ are those of Tables~\ref{tab:zero_shot} and \ref{tab:multitask_unseen}. Zero-shot transfer is attributable primarily to SFT: without it, neither evolution with the base LLM nor ReEvo improves significantly over HGS-PyVRP on any variant, whereas evolution from the SFT checkpoint does so on all three. GRPO then adds variant-dependent gains rather than a uniform advantage: single-task training improves further on the two harder variants, OVRPBL and OVRPBLTW, while multi-task training improves over single-task only on OVRPB. Both EvoHGS configurations outperform ReEvo on all three variants; while the difference between the multi-task configuration and ReEvo on OVRPBL is not statistically significant.

\begin{table}[!htbp]
\centering
\caption{\textbf{Zero-shot ablation and ReEvo comparison on three unseen VRP variants.} Mean gap (\%) with the sample SD over three independent runs, with paired tests against HGS-PyVRP (Org), the preceding ablation configuration, and ReEvo.}
\label{tab:zero_shot_combined_re}

\fontsize{8}{9.5}\selectfont
\setlength{\tabcolsep}{4pt}
\renewcommand{\arraystretch}{1.08}

\begin{adjustbox}{max width=\textwidth}
\begin{tabular}{lcccc}
\toprule
Method
& Mean Gap $\downarrow$
& vs. Org
& vs. prior ablation
& vs. ReEvo \\
& 
& $(z/p)$
& $(z/p)$
& $(z/p)$ \\
\midrule

\multicolumn{5}{c}{\textbf{OVRPB}} \\
\addlinespace[1pt]

ReEvo
& $0.010\,{\scriptstyle \pm 0.002}$
& $-1.509 / 0.934$
& \textemdash
& \textemdash \\

\addlinespace[1pt]

w/o SFT, w/ Evo
& $0.005\,{\scriptstyle \pm 0.009}$
& $-1.082 / 0.860$
& \textemdash
& \textemdash \\

w/ SFT, w/ Evo
& $\underline{-0.027}\,{\scriptstyle \pm 0.011}$
& $1.981 / \mathbf{0.024}^{*}$
& $2.439 / \mathbf{0.007}^{**}$
& \textemdash \\

\textbf{EvoHGS} Single-Task
& $\underline{-0.019}\,{\scriptstyle \pm 0.005}$
& $1.335 / 0.091$
& $0.486 / 0.314$
& $3.207 / \mathbf{<0.001}^{**}$ \\

\textbf{EvoHGS} Multi-Task
& $\underline{\mathbf{-0.038}}\,{\scriptstyle \pm 0.008}$
& $2.282 / \mathbf{0.011}^{*}$
& $2.137 / \mathbf{0.016}^{*}$
& $3.817 / \mathbf{<0.001}^{**}$ \\

\midrule
\multicolumn{5}{c}{\textbf{OVRPBL}} \\
\addlinespace[1pt]

ReEvo
& $\underline{-0.022}\,{\scriptstyle \pm 0.004}$
& $1.168 / 0.121$
& \textemdash
& \textemdash \\

\addlinespace[1pt]

w/o SFT, w/ Evo
& $\underline{-0.026}\,{\scriptstyle \pm 0.012}$
& $1.022 / 0.154$
& \textemdash
& \textemdash \\

w/ SFT, w/ Evo
& $\underline{-0.038}\,{\scriptstyle \pm 0.006}$
& $1.667 / \mathbf{0.048}^{*}$
& $0.316 / 0.376$
& \textemdash \\

\textbf{EvoHGS} Single-Task
& $\underline{\mathbf{-0.065}}\,{\scriptstyle \pm 0.011}$
& $3.990 / \mathbf{<0.001}^{**}$
& $3.898 / \mathbf{<0.001}^{**}$
& $2.325 / \mathbf{0.010}^{*}$ \\

\textbf{EvoHGS} Multi-Task
& $\underline{-0.063}\,{\scriptstyle \pm 0.006}$
& $3.475 / \mathbf{<0.001}^{**}$
& \textemdash
& $1.343 / 0.090$ \\

\midrule
\multicolumn{5}{c}{\textbf{OVRPBLTW}} \\
\addlinespace[1pt]

ReEvo
& $\underline{-0.0012}\,{\scriptstyle \pm 0.0016}$
& $0.235 / 0.407$
& \textemdash
& \textemdash \\

\addlinespace[1pt]

w/o SFT, w/ Evo
& $\underline{-0.0009}\,{\scriptstyle \pm 0.0014}$
& $0.201 / 0.420$
& \textemdash
& \textemdash \\

w/ SFT, w/ Evo
& $\underline{-0.0051}\,{\scriptstyle \pm 0.0005}$
& $1.870 / \mathbf{0.031}^{*}$
& $1.095 / 0.137$
& \textemdash \\

\textbf{EvoHGS} Single-Task
& $\underline{\mathbf{-0.0073}}\,{\scriptstyle \pm 0.0018}$
& $2.821 / \mathbf{0.002}^{**}$
& $2.585 / \mathbf{0.005}^{**}$
& $1.895 / \mathbf{0.029}^{*}$ \\

\textbf{EvoHGS} Multi-Task
& $\underline{-0.0065}\,{\scriptstyle \pm 0.0009}$
& $2.132 / \mathbf{0.017}^{*}$
& \textemdash
& $1.982 / \mathbf{0.024}^{*}$ \\

\bottomrule
\end{tabular}
\end{adjustbox}

\par\smallskip
{\raggedright\footnotesize
Gap (\%) is relative to HGS-PyVRP (Org); the lowest mean gap per variant is in bold, and negative gaps are underlined. $z/p$: Wilcoxon statistic and $p$-value; $^{*}p<0.05$, $^{**}p<0.01$. ``vs. prior ablation'' refers to the immediately preceding configuration in the ablation sequence. An em dash marks a comparison that was not evaluated.
\par}

\end{table}

\FloatBarrier

\section{Extended Experiments}
\label{app:extensions}
This appendix extends EvoHGS beyond the single-task, synthetic, crossover-only setting of the main text along three directions. Appendix~\ref{app:multitask_evolution} replaces the per-variant search with a multi-task search in which one shared model is fine-tuned jointly on the six seen variants, and evaluates the resulting operators on seen and unseen variants. Appendix~\ref{app:cvrplib} applies the operator evolved on synthetic CVRP instances to the CVRPLIB benchmark without further adaptation and adds a comparison with RFTHGS. Appendix~\ref{app:pop} changes the evolution target from the selective route exchange (SREX) crossover to the population management (POP) operator. In HGS~\citep{vidal2022hgs}, POP maintains separate feasible and infeasible subpopulations and ranks individuals by a biased fitness that combines solution cost with the contribution to population diversity; this fitness drives both parent selection and survivor selection, during which a subpopulation that exceeds its size limit is reduced by discarding clones and the individuals with the worst biased fitness. POP thus governs the balance between intensification and diversification of the whole search rather than the construction of a single offspring, which makes it a more tightly coupled target than SREX.

\subsection{Multi-Task Evolutionary Search}
\label{app:multitask_evolution}

In the multi-task setting, EvoHGS fine-tunes a single shared language model across the six VRP variants $\tau \in \pazocal{T}$ (CVRP, OVRP, VRPB, VRPTW, VRPL, and OVRPTW). Within each evolutionary round, candidate generation, evaluation, and pool maintenance remain independent per variant; because the candidate pools are disjoint, a collapse triggered by stagnation in one variant (e.g., CVRP) does not disturb the search in another (e.g., VRPTW). The evaluation data from all variants are then merged into a single batch for one shared GRPO update. To prevent variants with intrinsically larger reward scales from dominating this update, we rescale rewards per task while leaving the rule-based penalties untouched: invalid candidates ($c \in \pazocal{I}_\tau$), which receive the penalties $\psi(c)$ for compilation or abstract-syntax-tree errors, retain their raw negative rewards $r^{\text{raw}}_c$ defined in $\S$~\ref{sec4:rl}, whereas the rewards of valid candidates are standardized within each variant's pool $\pazocal{P}_\tau$ using z-scores and passed through a $\tanh$ projection:
\[
r^{\text{train}}_c =
    \begin{cases}
    \tanh\left( \frac{r^{\text{raw}}_c-\mu_\tau}{\sigma_\tau} \right), & c \notin \pazocal{I}_\tau \text{ and } \sigma_\tau > 10^{-12},\\
    0, & c \notin \pazocal{I}_\tau \text{ and } \sigma_\tau \le 10^{-12},\\
    r^{\text{raw}}_c, & c \in \pazocal{I}_\tau.
    \end{cases}
\]
where $\mu_\tau$ and $\sigma_\tau$ are the mean and standard deviation of the raw rewards over the valid subset of $\pazocal{P}_\tau$. The shared model thus learns equitably from valid improvements across all variants, while syntax violations retain strict, unscaled penalties.

\paragraph{Results on seen variants.}
Table~\ref{tab:multitask_seen} compares the multi-task operator with HGS-PyVRP and the single-task operators of Table~\ref{tab:vrp_benchmark_six_variants}. The shared search retains most of the benefit over HGS-PyVRP but loses the variant-specific edge: single-task attains the lower gap in most settings, including every variant at the evolution scale $n=100$, and multi-task is lower only at some larger sizes. Appendix~\ref{app:rebuttal_zero_shot} provides the corresponding zero-shot ablations.

\begin{table}[htbp]
\centering
\caption{\textbf{Multi-task EvoHGS on six seen VRP variants, compared with HGS-PyVRP and single-task EvoHGS.} Objectives and gaps (\%) at $n\in\{100,500,1000\}$.}
\label{tab:multitask_seen}
\footnotesize
\setlength{\tabcolsep}{4pt}
\renewcommand{\arraystretch}{1.0}
\begin{adjustbox}{max width=\linewidth}
\begin{tabular}{@{}llrrrrrr@{}}
\toprule
Variant & Method & \multicolumn{2}{c}{$n=100$} & \multicolumn{2}{c}{$n=500$} & \multicolumn{2}{c}{$n=1000$} \\
\cmidrule(lr){3-4}\cmidrule(lr){5-6}\cmidrule(lr){7-8}
& & Obj. & Gap & Obj. & Gap & Obj. & Gap \\
\midrule
\multirow{3}{*}{CVRP} & HGS-PyVRP & 15.785 & $*$ & 37.743 & $*$ & 51.313 & $*$ \\
 & \textbf{EvoHGS} Single-Task & 15.760 & \underline{\textbf{-0.16}} & 37.763 & \textbf{0.05} & 51.346 & \textbf{0.06} \\
 & \textbf{EvoHGS} Multi-Task & 15.761 & \underline{-0.15} & 37.790 & 0.12 & 51.353 & 0.08 \\
\midrule
\multirow{3}{*}{OVRP} & HGS-PyVRP & 10.004 & $*$ & 23.212 & $*$ & 32.895 & $*$ \\
 & \textbf{EvoHGS} Single-Task & 9.992 & \underline{\textbf{-0.13}} & 23.212 & \textbf{0.00} & 32.928 & 0.10 \\
 & \textbf{EvoHGS} Multi-Task & 10.003 & \underline{-0.01} & 23.229 & 0.07 & 32.862 & \underline{\textbf{-0.10}} \\
\midrule
\multirow{3}{*}{VRPB} & HGS-PyVRP & 14.314 & $*$ & 33.833 & $*$ & 47.632 & $*$ \\
 & \textbf{EvoHGS} Single-Task & 14.299 & \underline{\textbf{-0.11}} & 33.814 & \underline{\textbf{-0.06}} & 47.517 & \underline{\textbf{-0.24}} \\
 & \textbf{EvoHGS} Multi-Task & 14.316 & 0.02 & 33.830 & \underline{-0.01} & 47.633 & 0.00 \\
\midrule
\multirow{3}{*}{VRPTW} & HGS-PyVRP & 25.178 & $*$ & 94.474 & $*$ & 182.073 & $*$ \\
 & \textbf{EvoHGS} Single-Task & 25.126 & \underline{\textbf{-0.21}} & 94.433 & \underline{-0.04} & 181.880 & \underline{\textbf{-0.11}} \\
 & \textbf{EvoHGS} Multi-Task & 25.171 & \underline{-0.03} & 94.430 & \underline{\textbf{-0.05}} & 181.931 & \underline{-0.08} \\
\midrule
\multirow{3}{*}{VRPL} & HGS-PyVRP & 15.695 & $*$ & 37.045 & $*$ & 50.445 & $*$ \\
 & \textbf{EvoHGS} Single-Task & 15.672 & \underline{\textbf{-0.14}} & 37.041 & \underline{\textbf{-0.01}} & 50.487 & 0.08 \\
 & \textbf{EvoHGS} Multi-Task & 15.706 & 0.07 & 37.050 & 0.01 & 50.426 & \underline{\textbf{-0.04}} \\
\midrule
\multirow{3}{*}{OVRPTW} & HGS-PyVRP & 14.092 & $*$ & 48.522 & $*$ & 84.314 & $*$ \\
 & \textbf{EvoHGS} Single-Task & 14.071 & \underline{\textbf{-0.15}} & 48.467 & \underline{\textbf{-0.11}} & 84.076 & \underline{\textbf{-0.28}} \\
 & \textbf{EvoHGS} Multi-Task & 14.080 & \underline{-0.09} & 48.578 & 0.12 & 84.221 & \underline{-0.11} \\
\bottomrule
\end{tabular}
\end{adjustbox}
\par\smallskip
{\raggedright\footnotesize
Evolution uses $n=100$ instances.
HGS-PyVRP and single-task EvoHGS rows repeat the Table~\ref{tab:vrp_benchmark_six_variants} entries; $*$ marks the reference.
Gaps (\%) are relative to HGS-PyVRP; lower is better.
The lowest gap in each column is in bold, and negative gaps, i.e., improvements over HGS-PyVRP, are underlined.
All entries reported in the table are mean values over three independent runs.
\par}
\end{table}

\paragraph{Results on unseen variants.}
Table~\ref{tab:multitask_unseen} repeats this comparison, with ReEvo, on the ten unseen variants of Table~\ref{tab:zero_shot_full}, whose single-task and ReEvo rows are reused. Both EvoHGS operators improve over HGS-PyVRP in most settings, and ReEvo never attains the lowest gap. The split follows the constraint type: multi-task is generally lower on the variants without time windows (OVRPB, OVRPL, VRPBL, OVRPBL), whereas single-task is lower in almost every setting with time windows. Multi-task training thus shifts transfer toward the open-route, backhaul, and route-length combinations closest to the jointly trained tasks rather than yielding a uniform zero-shot advantage.

\begin{table*}[htbp]
\centering
\caption{\textbf{Multi-task EvoHGS on ten unseen VRP variants, compared with HGS-PyVRP, ReEvo, and single-task EvoHGS.} Objectives and gaps (\%) at $n\in\{100,500,1000\}$ under zero-shot transfer.}
\label{tab:multitask_unseen}
\footnotesize
\setlength{\tabcolsep}{4pt}
\renewcommand{\arraystretch}{1.0}
\newcommand{\zvm}[1]{\rotatebox[origin=c]{90}{\scalebox{0.8}{\textnormal{\footnotesize #1}}}}
\begin{adjustbox}{max width=\textwidth}
\begin{tabular}{
c
c cc cc cc
@{\hspace{12pt}}
c cc cc cc
}
\toprule
\textbf{Method}
& \textbf{Variant}
& \multicolumn{2}{c}{$n=100$}
& \multicolumn{2}{c}{$n=500$}
& \multicolumn{2}{c}{$n=1000$}
& \textbf{Variant}
& \multicolumn{2}{c}{$n=100$}
& \multicolumn{2}{c}{$n=500$}
& \multicolumn{2}{c}{$n=1000$} \\
\cmidrule(lr){3-4}\cmidrule(lr){5-6}\cmidrule(lr){7-8}
\cmidrule(lr){10-11}\cmidrule(lr){12-13}\cmidrule(lr){14-15}
&
& \textbf{Obj.} & \textbf{Gap$\downarrow$}
& \textbf{Obj.} & \textbf{Gap$\downarrow$}
& \textbf{Obj.} & \textbf{Gap$\downarrow$}
&
& \textbf{Obj.} & \textbf{Gap$\downarrow$}
& \textbf{Obj.} & \textbf{Gap$\downarrow$}
& \textbf{Obj.} & \textbf{Gap$\downarrow$} \\
\midrule
HGS-PyVRP
& \multirow{4}{*}{\zvm{OVRPB}}
& 10.405 & $*$ & 25.797 & $*$ & 36.935 & $*$
& \multirow{4}{*}{\zvm{OVRPL}}
& 9.779 & $*$ & 23.289 & $*$ & 32.925 & $*$ \\
ReEvo
&
& 10.406 & 0.010 & 25.874 & 0.299 & 37.087 & 0.411
&
& 9.787 & 0.077 & 23.337 & 0.206 & 33.061 & 0.414 \\
\textbf{EvoHGS} Single-Task
&
& 10.403 & \underline{-0.019} & 25.799 & 0.008 & 36.951 & 0.044
&
& 9.776 & \underline{\textbf{-0.032}} & 23.295 & 0.025 & 33.077 & 0.463 \\
\textbf{EvoHGS} Multi-Task
&
& 10.401 & \underline{\textbf{-0.038}} & 25.787 & \underline{\textbf{-0.040}} & 36.924 & \underline{\textbf{-0.030}}
&
& 9.782 & 0.030 & 23.288 & \underline{\textbf{-0.008}} & 32.959 & \textbf{0.104} \\

\midrule[0.3pt]
\addlinespace[1pt]

HGS-PyVRP
& \multirow{4}{*}{\zvm{VRPBL}}
& 14.499 & $*$ & 33.934 & $*$ & 48.054 & $*$
& \multirow{4}{*}{\zvm{VRPBTW}}
& 27.474 & $*$ & 112.945 & $*$ & 191.144 & $*$ \\
ReEvo
&
& 14.503 & 0.026 & 34.085 & 0.445 & 48.262 & 0.433
&
& 27.498 & 0.089 & 113.855 & 0.806 & 191.803 & 0.345 \\

\textbf{EvoHGS} Single-Task
&
& 14.485 & \underline{-0.097} & 33.982 & \textbf{0.141} & 48.059 & \textbf{0.011}
&
& 27.447 & \underline{\textbf{-0.097}} & 112.747 & \underline{\textbf{-0.175}} & 191.039 & \underline{\textbf{-0.055}} \\
\textbf{EvoHGS} Multi-Task
&
& 14.484 & \underline{\textbf{-0.103}} & 33.993 & 0.174 & 48.166 & 0.233
&
& 27.483 & 0.032 & 113.104 & 0.141 & 191.092 & \underline{-0.027} \\

\midrule[0.3pt]
\addlinespace[1pt]

HGS-PyVRP
& \multirow{4}{*}{\zvm{VRPLTW}}
& 25.076 & $*$ & 92.931 & $*$ & 178.989 & $*$
& \multirow{4}{*}{\zvm{OVRPBL}}
& 10.410 & $*$ & 25.363 & $*$ & 37.044 & $*$ \\
ReEvo
&
& 25.101 & 0.099 & 93.162 & 0.249 & 179.491 & 0.281
&
& 10.408 & \underline{-0.022} & 25.451 & 0.348 & 37.175 & 0.355 \\
\textbf{EvoHGS} Single-Task
&
& 25.065 & \underline{\textbf{-0.046}} & 92.773 & \underline{\textbf{-0.170}} & 178.998 & \textbf{0.005}
&
& 10.403 & \underline{\textbf{-0.065}} & 25.376 & 0.050 & 37.053 & 0.024 \\
\textbf{EvoHGS} Multi-Task
&
& 25.089 & 0.049 & 92.897 & \underline{-0.037} & 179.055 & 0.037
&
& 10.403 & \underline{-0.063} & 25.367 & \textbf{0.019} & 37.020 & \underline{\textbf{-0.063}} \\

\midrule[0.3pt]
\addlinespace[1pt]

HGS-PyVRP
& \multirow{4}{*}{\zvm{OVRPBTW}}
& 15.760 & $*$ & 54.565 & $*$ & 97.607 & $*$
& \multirow{4}{*}{\zvm{OVRPLTW}}
& 14.203 & $*$ & 51.067 & $*$ & 88.828 & $*$ \\
ReEvo
&
& 15.768 & 0.052 & 54.722 & 0.287 & 97.769 & 0.166
&
& 14.206 & 0.020 & 51.255 & 0.368 & 89.092 & 0.297 \\
\textbf{EvoHGS} Single-Task
&
& 15.748 & \underline{\textbf{-0.073}} & 54.444 & \underline{\textbf{-0.222}} & 97.134 & \underline{\textbf{-0.485}}
&
& 14.191 & \underline{\textbf{-0.085}} & 50.990 & \underline{\textbf{-0.150}} & 88.667 & \underline{\textbf{-0.181}} \\
\textbf{EvoHGS} Multi-Task
&
& 15.757 & \underline{-0.022} & 54.483 & \underline{-0.150} & 97.423 & \underline{-0.188}
&
& 14.197 & \underline{-0.046} & 50.992 & \underline{-0.146} & 88.760 & \underline{-0.076} \\

\midrule[0.3pt]
\addlinespace[1pt]

HGS-PyVRP
& \multirow{4}{*}{\zvm{VRPBLTW}}
& 27.499 & $*$ & 102.475 & $*$ & 196.410 & $*$
& \multirow{4}{*}{\zvm{OVRPBLTW}}
& 15.760 & $*$ & 54.231 & $*$ & 97.088 & $*$ \\
ReEvo
&
& 27.509 & 0.035 & 102.835 & 0.351 & 196.790 & 0.193
&
& 15.760 & \underline{-0.001} & 54.381 & 0.276 & 97.353 & 0.273 \\
\textbf{EvoHGS} Single-Task
&
& 27.450 & \underline{\textbf{-0.177}} & 102.344 & \underline{\textbf{-0.128}} & 196.134 & \underline{\textbf{-0.140}}
&
& 15.759 & \underline{\textbf{-0.007}} & 54.087 & \underline{-0.265} & 96.709 & \underline{\textbf{-0.391}} \\
\textbf{EvoHGS} Multi-Task
&
& 27.458 & \underline{-0.151} & 102.455 & \underline{-0.019} & 196.211 & \underline{-0.101}
&
& 15.759 & \underline{-0.007} & 54.074 & \underline{\textbf{-0.289}} & 96.957 & \underline{-0.135} \\
\bottomrule
\end{tabular}
\end{adjustbox}
\par\smallskip
{\raggedright\footnotesize
$*$ marks the reference.
Gaps (\%) are relative to HGS-PyVRP; lower is better.
The lowest gap in each column is in shown in bold, and negative gaps, i.e., improvements over HGS-PyVRP, are underlined.
All entries reported in the table are mean values over three independent runs.
\par}
\end{table*}

\FloatBarrier

\FloatBarrier
\subsection{CVRPLIB Benchmark}
\label{app:cvrplib}

We evaluate operators evolved on synthetic CVRP instances with $n=100$ ($\S$~\ref{sec5:exp}) directly on the CVRPLIB X set, without further evolution or fine-tuning; gaps are computed relative to the HGS-PyVRP baseline at the same budget.

\label{app:cvrplib_rfthgs}
We compare RFTHGS, ReEvo, and EvoHGS at 800, 1000, and 1200 HGS iterations under two protocols. First, we retrain RFTHGS ourselves: its released VERL configuration requires eight GPUs, so we ported it to TRL/Unsloth to train Qwen3-14B on a single NVIDIA RTX A6000, matching the hardware of EvoHGS's SFT (EvoHGS's RL fine-tuning uses two such GPUs), keeping all other comparable settings unchanged. Of ten operators sampled from checkpoint 50, only three compiled; Table~\ref{tab:cvrplib_checkpoint_comparison} compares them with the three evolved SREX operators of ReEvo and EvoHGS. EvoHGS-SREX attains the lowest mean gap at every budget and is never worse than RFTHGS in any size group, whereas RFTHGS improves over HGS-PyVRP only on the smallest instances. Second, to remove the dependence on our reproduction, we evaluate the crossover snippets released in the RFTHGS OpenReview supplementary material and reproduce their gaps under seed 0, obtaining results broadly in line with the original paper. ReEvo and EvoHGS are represented at each budget by the operator with the median gap among their three runs, so that no comparison is driven by a best run, and every method is tested against HGS-PyVRP with the paired test of Appendix~\ref{app:stat_sig} within each size group. As Table~\ref{tab:cvrplib_snippet_tests} shows, no RFTHGS comparison is statistically significant. EvoHGS-POP achieves statistical significance in roughly half of the comparisons, whereas ReEvo-POP and EvoHGS-SREX do so in fewer cases. These results characterize the evaluated implementations and protocols; they do not imply that RFTHGS cannot improve HGS under other training or evaluation settings.

\begin{table}[!htbp]
\centering
\caption{\textbf{Checkpoint-sampled RFTHGS operators versus the evolved ReEvo and EvoHGS crossover operators on the CVRPLIB X set.} Mean gap (\%, lower is better) relative to HGS-PyVRP at the same budget over three operators per method, with the sample SD in smaller type; The "Mean" colomn averages across the five size groups. The lowest value in each column within a budget block is in bold, and negative gaps (improvements over HGS-PyVRP) are underlined.}
\label{tab:cvrplib_checkpoint_comparison}
\footnotesize
\setlength{\tabcolsep}{3.5pt}
\renewcommand{\arraystretch}{1.05}
\newcommand{\cpstat}[2]{#1{\tiny\,\ensuremath{\pm}#2}}
\begin{adjustbox}{max width=\linewidth}
\begin{tabular}{@{}llrrrrrr@{}}
\toprule
Budget & Method & $[100,200)$ & $[200,400)$ & $[400,600)$ & $[600,800)$ & $[800,1000]$ & Mean \\
\midrule
\multirow{3}{*}{800} & RFTHGS & \cpstat{\underline{-0.05}}{0.01} & \cpstat{0.20}{0.05} & \cpstat{0.01}{0.01} & \cpstat{0.13}{0.05} & \cpstat{0.18}{0.03} & 0.09 \\
 & ReEvo-SREX & \cpstat{\underline{-0.08}}{0.07} & \cpstat{0.14}{0.01} & \cpstat{0.03}{0.05} & \cpstat{0.14}{0.01} & \cpstat{\underline{-0.13}}{0.12} & 0.02 \\
 & EvoHGS-SREX & \cpstat{\underline{\textbf{-0.13}}}{0.09} & \cpstat{\underline{\textbf{-0.07}}}{0.08} & \cpstat{\underline{\textbf{-0.08}}}{0.03} & \cpstat{\textbf{0.04}}{0.03} & \cpstat{\underline{\textbf{-0.15}}}{0.12} & \underline{\textbf{-0.08}} \\
\midrule
\multirow{3}{*}{1000} & RFTHGS & \cpstat{\underline{-0.05}}{0.01} & \cpstat{0.20}{0.02} & \cpstat{0.04}{0.02} & \cpstat{0.16}{0.04} & \cpstat{0.19}{0.01} & 0.11 \\
 & ReEvo-SREX & \cpstat{\underline{-0.12}}{0.11} & \cpstat{0.19}{0.04} & \cpstat{\textbf{0.03}}{0.01} & \cpstat{0.10}{0.01} & \cpstat{\underline{\textbf{-0.14}}}{0.13} & 0.01 \\
 & EvoHGS-SREX & \cpstat{\underline{\textbf{-0.14}}}{0.09} & \cpstat{\underline{\textbf{-0.01}}}{0.08} & \cpstat{\textbf{0.03}}{0.01} & \cpstat{\textbf{0.02}}{0.02} & \cpstat{\underline{-0.13}}{0.13} & \underline{\textbf{-0.05}} \\
\midrule
\multirow{3}{*}{1200} & RFTHGS & \cpstat{\underline{-0.03}}{0.03} & \cpstat{0.20}{0.01} & \cpstat{0.03}{0.02} & \cpstat{0.11}{0.03} & \cpstat{0.18}{0.00} & 0.10 \\
 & ReEvo-SREX & \cpstat{\underline{-0.07}}{0.13} & \cpstat{0.16}{0.08} & \cpstat{\textbf{0.01}}{0.05} & \cpstat{0.09}{0.01} & \cpstat{\underline{-0.11}}{0.10} & 0.02 \\
 & EvoHGS-SREX & \cpstat{\underline{\textbf{-0.12}}}{0.03} & \cpstat{\textbf{0.00}}{0.08} & \cpstat{0.03}{0.01} & \cpstat{\textbf{0.03}}{0.09} & \cpstat{\underline{\textbf{-0.14}}}{0.12} & \underline{\textbf{-0.04}} \\
\bottomrule
\end{tabular}
\end{adjustbox}
\par\smallskip
\parbox{\linewidth}{\scriptsize Budget is the number of HGS iterations. RFTHGS uses the three compilable candidates among ten sampled at checkpoint 50; ReEvo-SREX and EvoHGS-SREX use their three evolved crossover operators.}
\end{table}

\begin{table*}[htbp!]
\centering
\scriptsize
\setlength{\tabcolsep}{3pt}
\renewcommand{\arraystretch}{1.1}
\caption{\textbf{Paired comparisons of the released RFTHGS crossover snippets, alongside the ReEvo and EvoHGS operators, against HGS-PyVRP on the CVRPLIB X set.} Each cell reports $\Delta$Gap (\%) / $\Delta$Time (s), with the paired-test $p$-value in parentheses.}
\label{tab:cvrplib_snippet_tests}
\begin{adjustbox}{max width=\textwidth}
\begin{tabular}{@{}llccccc@{}}
\toprule
Budget & Method & $n \in [100,200)$ & $n \in [200,400)$ & $n \in [400,600)$ & $n \in [600,800)$ & $n \in [800,1000]$ \\
\midrule
\multirow{4}{*}{800}
 & RFTHGS    & \underline{-0.01} / -0.04 (0.765) & \underline{-0.09} / -1.34 (0.492) & +0.02 / +0.04 (0.629) & \underline{\textbf{-0.10}} / -4.12 (0.480) & \underline{-0.06} / -1.41 (0.508) \\
 & EvoHGS-SREX & \underline{-0.12} / +0.07 (0.089) & \underline{-0.07} / +0.39 (0.357) & \underline{-0.07} / -1.04 (0.163) & +0.03 / +0.41 (0.913) & \underline{-0.15} / -0.53 (0.104) \\
 & ReEvo-POP  & \underline{\textbf{-0.20}} / -0.37 (\textbf{0.021}$^{*}$) & \underline{-0.17} / +0.14 (\textbf{0.030}$^{*}$) & \underline{\textbf{-0.26}} / -1.74 (\textbf{0.003}$^{**}$) & \underline{\textbf{-0.10}} / -4.27 (0.079) & \underline{\textbf{-0.27}} / -1.61 (\textbf{0.046}$^{*}$) \\
 & EvoHGS-POP & \underline{-0.15} / +0.61 (\textbf{0.036}$^{*}$) & \underline{\textbf{-0.22}} / +1.43 (\textbf{$<0.001$}) & \underline{-0.16} / +0.68 (\textbf{0.047}$^{*}$) & \underline{-0.07} / +0.82 (0.154) & \underline{-0.24} / -9.13 (\textbf{0.025}$^{*}$) \\
\midrule
\multirow{4}{*}{1000}
 & RFTHGS    & \underline{-0.03} / +0.06 (0.881) & \underline{-0.04} / -1.37 (0.994) & +0.04 / -0.50 (0.421) & \underline{-0.07} / -7.31 (0.530) & \underline{-0.04} / +5.66 (0.575) \\
 & EvoHGS-SREX & \underline{-0.13} / +0.71 (\textbf{0.045}$^{*}$) & 0.00 / +1.34 (0.405) & +0.02 / -5.65 (0.781) & +0.02 / -11.46 (0.779) & \underline{-0.13} / -1.74 (0.104) \\
 & ReEvo-POP  & \underline{-0.12} / -0.09 (0.086) & \underline{-0.06} / +0.27 (0.122) & \underline{\textbf{-0.28}} / -0.45 (\textbf{0.002}$^{**}$) & \underline{-0.05} / -6.36 (0.319) & \underline{-0.13} / -11.83 (0.091) \\
 & EvoHGS-POP & \underline{\textbf{-0.16}} / +0.15 (\textbf{0.024}$^{*}$) & \underline{\textbf{-0.13}} / +1.82 (\textbf{0.020}$^{*}$) & \underline{-0.12} / -0.40 (\textbf{0.046}$^{*}$) & \underline{\textbf{-0.09}} / -5.89 (0.068) & \underline{\textbf{-0.18}} / -12.70 (0.055) \\
\midrule
\multirow{4}{*}{1200}
 & RFTHGS    & \underline{-0.06} / -0.02 (0.469) & +0.03 / -1.34 (0.502) & +0.04 / -0.05 (0.687) & \underline{-0.05} / -7.64 (0.583) & \underline{-0.01} / +8.62 (0.878) \\
 & EvoHGS-SREX & \underline{-0.11} / +0.16 (0.079) & 0.00 / -0.59 (0.676) & +0.03 / +3.48 (0.796) & +0.02 / +8.90 (0.700) & \underline{-0.13} / -21.20 (0.081) \\
 & ReEvo-POP  & \underline{-0.11} / -0.51 (\textbf{0.026}$^{*}$) & \underline{\textbf{-0.11}} / -1.18 (0.173) & \underline{-0.10} / -2.64 (0.176) & \underline{-0.06} / -0.58 (0.107) & \underline{-0.16} / -17.42 (0.091) \\
 & EvoHGS-POP & \underline{\textbf{-0.13}} / +0.98 (\textbf{0.043}$^{*}$) & \underline{-0.11} / +1.79 (0.086) & \underline{\textbf{-0.13}} / -2.20 (\textbf{0.035}$^{*}$) & \underline{\textbf{-0.08}} / +3.68 (\textbf{0.025}$^{*}$) & \underline{\textbf{-0.18}} / -37.63 (0.065) \\
\bottomrule
\end{tabular}
\end{adjustbox}
\par\smallskip
{\raggedright\scriptsize
Budget is the number of HGS iterations; $\Delta$ is method minus HGS-PyVRP at the same budget, so negative $\Delta$Gap favors the method. ReEvo and EvoHGS entries use the operator with the median gap among their three runs; RFTHGS entries are its released snippets. SREX and POP denote the crossover and population-management targets. Bold marks the lowest $\Delta$Gap in each column of a budget block and $p<0.05$; negative $\Delta$Gap values are underlined; $^{*}p<0.05$, $^{**}p<0.01$.
\par}
\end{table*}

\paragraph{Runtime.}
In Table~\ref{tab:cvrplib_snippet_tests}, every method stays within 2\,s of HGS-PyVRP on instances with fewer than 400 customers; larger differences, of both signs, appear only on larger instances. For EvoHGS-SREX, since local search dominates the cost of an HGS iteration, offspring that preserve good route segments and assign clients more coherently may start closer to a local optimum and require fewer local-search moves; offspring that violate fewer constraints may also reduce repair and penalty computations. For EvoHGS-POP, which yields the largest speedups (up to 37.6\,s), 
\rev{population management is dominated by pairwise diversity distances, whose number grows quadratically with the population size; a policy that discards individuals more aggressively or keeps a smaller population makes each iteration cheaper. Consistent with this, the speedups of EvoHGS-POP}
{\unskip\ the evolved operator changes only how the two parents are selected (Appendix~\ref{app:pop}): the mate is the best of a pool of tournament candidates, is never the first parent itself, and is penalised rather than rejected for its diversity. Such fitter and less redundant parent pairs may yield offspring that start closer to a local optimum and need fewer local-search moves, and selection itself requires about half as many diversity evaluations per call. The speedups of EvoHGS-POP} occur mainly on the largest instances ($n\in[800,1000]$), where every budget shows a reduction.

\subsection{Evolution of Population Management}
\label{app:pop}

To assess whether EvoHGS extends beyond crossover evolution, we switch the evolution target from selective route exchange (SREX) to population management (POP), keeping all other experimental settings and HGS components fixed; ReEvo uses the same target and budget, and both methods run with \texttt{MaxIterations = 1000}. Table~\ref{tab:pop-comparison} evaluates the resulting operators on the seen CVRP and OVRP tasks and, for zero-shot transfer, applies the POP design evolved on OVRP at $n=100$ without further adaptation to OVRPB, OVRPBL, and OVRPBLTW, which progressively add backhaul, route-length, and time-window constraints. Gaps are computed as $100(f_{\mathrm{method}}-f_{\mathrm{HGS}})/f_{\mathrm{HGS}}$ and reported as the mean and sample SD across the three aggregate run gaps, and the last two columns report the paired tests described in Appendix~\ref{app:stat_sig} at $n=100$. EvoHGS-POP attains the lowest mean objective in every seen and unseen setting and improves significantly over HGS-PyVRP on all five variants. Its improvement over ReEvo-POP is also statistically significant on all variants except OVRPBL, where its lower mean gap does not establish a significant improvement.

\begin{table*}[!htbp]
\centering
\caption{\textbf{Population-management (POP) evolution on seen tasks and zero-shot transfer to unseen variants.} Objectives and gaps (\%) relative to HGS-PyVRP report the mean and sample SD (smaller type) over three independent runs. Here, $z$ and $p$ denote the standardized test statistic and $p$-value from the one-sided paired Wilcoxon signed-rank test ($n=100$). Bold text indicates the lowest mean gap per column block or statistical significance ($p < 0.05$); underlined gaps indicate strictly positive improvements over HGS-PyVRP.}
\label{tab:pop-comparison}
\scriptsize
\setlength{\tabcolsep}{2.5pt}
\renewcommand{\arraystretch}{0.95}
\newcommand{\popstat}[2]{#1{\tiny\,\ensuremath{\pm}#2}}
\begin{adjustbox}{max width=\textwidth}
\begin{tabular}{@{}llrrrrrrcc@{}}
\toprule
Variant & Method & \multicolumn{2}{c}{$n=100$} & \multicolumn{2}{c}{$n=500$} & \multicolumn{2}{c}{$n=1000$} & vs. Org & vs. ReEvo-POP \\
\cmidrule(lr){3-4}\cmidrule(lr){5-6}\cmidrule(lr){7-8}\cmidrule(lr){9-9}\cmidrule(lr){10-10}
& & Obj & Gap & Obj & Gap & Obj & Gap & $(z/p)$ & $(z/p)$ \\
\midrule
\multicolumn{10}{@{}l}{\textit{Seen tasks}} \\
\multirow{4}{*}{CVRP} & HGS-PyVRP & 15.785 & --- & 37.743 & --- & 51.313 & --- & \textemdash & \textemdash \\
 & ReEvo-POP & \popstat{15.769}{0.005} & \popstat{\underline{-0.103}}{0.033} & \popstat{37.705}{0.078} & \popstat{\underline{-0.101}}{0.207} & \popstat{51.215}{0.080} & \popstat{\underline{-0.190}}{0.157} & $1.453 / 0.073$ & \textemdash \\
 & EvoHGS-SREX & \popstat{15.760}{0.002} & \popstat{\underline{-0.156}}{0.013} & \popstat{37.763}{0.064} & \popstat{0.051}{0.169} & \popstat{51.346}{0.031} & \popstat{0.064}{0.059} & \textemdash & \textemdash \\
 & EvoHGS-POP & \popstat{15.758}{0.004} & \popstat{\underline{\textbf{-0.169}}}{0.025} & \popstat{37.684}{0.071} & \popstat{\underline{\textbf{-0.156}}}{0.189} & \popstat{51.098}{0.092} & \popstat{\underline{\textbf{-0.419}}}{0.179} & $2.602 / \mathbf{0.005}^{**}$ & $2.186 / \mathbf{0.014}^{*}$ \\
\midrule
\multirow{4}{*}{OVRP} & HGS-PyVRP & 10.004 & --- & 23.212 & --- & 32.895 & --- & \textemdash & \textemdash \\
 & ReEvo-POP & \popstat{9.993}{0.007} & \popstat{\underline{-0.108}}{0.070} & \popstat{23.190}{0.042} & \popstat{\underline{-0.093}}{0.179} & \popstat{32.820}{0.031} & \popstat{\underline{-0.229}}{0.094} & $1.913 / \mathbf{0.028}^{*}$ & \textemdash \\
 & EvoHGS-SREX & \popstat{9.992}{0.003} & \popstat{\underline{-0.125}}{0.027} & \popstat{23.212}{0.021} & \popstat{\underline{-0.001}}{0.091} & \popstat{32.928}{0.021} & \popstat{0.101}{0.064} & \textemdash & \textemdash \\
 & EvoHGS-POP & \popstat{9.987}{0.002} & \popstat{\underline{\textbf{-0.167}}}{0.017} & \popstat{23.155}{0.020} & \popstat{\underline{\textbf{-0.246}}}{0.088} & \popstat{32.693}{0.049} & \popstat{\underline{\textbf{-0.613}}}{0.150} & $3.414 / \mathbf{<0.001}^{**}$ & $2.681 / \mathbf{0.004}^{**}$ \\
\midrule
\multicolumn{10}{@{}l}{\textit{Unseen variants: zero-shot transfer of the POP design evolved on OVRP}} \\
\multirow{3}{*}{OVRPB} & HGS-PyVRP & 10.405 & --- & 25.797 & --- & 36.935 & --- & \textemdash & \textemdash \\
 & ReEvo-POP & \popstat{10.412}{0.003} & \popstat{0.063}{0.032} & \popstat{25.786}{0.031} & \popstat{\underline{-0.044}}{0.119} & \popstat{36.893}{0.107} & \popstat{\underline{-0.113}}{0.291} & $0.143 / 0.443$ & \textemdash \\
 & EvoHGS-POP & \popstat{10.404}{0.001} & \popstat{\underline{\textbf{-0.011}}}{0.007} & \popstat{25.661}{0.014} & \popstat{\underline{\textbf{-0.529}}}{0.055} & \popstat{36.681}{0.022} & \popstat{\underline{\textbf{-0.688}}}{0.060} & $1.760 / \mathbf{0.039}^{*}$ & $2.400 / \mathbf{0.008}^{**}$ \\
\midrule
\multirow{3}{*}{OVRPBL} & HGS-PyVRP & 10.410 & --- & 25.363 & --- & 37.044 & --- & \textemdash & \textemdash \\
 & ReEvo-POP & \popstat{10.406}{0.005} & \popstat{\underline{-0.040}}{0.050} & \popstat{25.343}{0.045} & \popstat{\underline{-0.077}}{0.179} & \popstat{36.975}{0.102} & \popstat{\underline{-0.186}}{0.274} & $1.259 / 0.104$ & \textemdash \\
 & EvoHGS-POP & \popstat{10.403}{0.001} & \popstat{\underline{\textbf{-0.073}}}{0.006} & \popstat{25.238}{0.022} & \popstat{\underline{\textbf{-0.492}}}{0.087} & \popstat{36.738}{0.037} & \popstat{\underline{\textbf{-0.827}}}{0.101} & $1.763 / \mathbf{0.039}^{*}$ & $1.134 / 0.128$ \\
\midrule
\multirow{3}{*}{OVRPBLTW} & HGS-PyVRP & 15.760 & --- & 54.231 & --- & 97.088 & --- & \textemdash & \textemdash \\
 & ReEvo-POP & \popstat{15.764}{0.005} & \popstat{0.027}{0.034} & \popstat{54.160}{0.188} & \popstat{\underline{-0.132}}{0.346} & \popstat{97.046}{0.312} & \popstat{\underline{-0.043}}{0.321} & $-0.525 / 0.700$ & \textemdash \\
 & EvoHGS-POP & \popstat{15.758}{0.002} & \popstat{\underline{\textbf{-0.013}}}{0.014} & \popstat{53.897}{0.087} & \popstat{\underline{\textbf{-0.616}}}{0.160} & \popstat{96.302}{0.271} & \popstat{\underline{\textbf{-0.809}}}{0.279} & $1.844 / \mathbf{0.033}^{*}$ & $2.726 / \mathbf{0.003}^{**}$ \\
\bottomrule
\end{tabular}
\end{adjustbox}
\par\smallskip
\parbox{\textwidth}{\scriptsize$z/p$: Wilcoxon statistic and $p$-value; $^{*}p<0.05$, $^{**}p<0.01$. EvoHGS-SREX rows repeat the archived single-task means of Table~\ref{tab:vrp_benchmark_six_variants} (SDs from Table~\ref{tab:llm_statistics}) and are not tested. An em dash marks a non-applicable comparison.}
\end{table*}

\paragraph{Rule-level ablation.}
As seen with the SREX operator, EvoHGS can synthesize and optimize complete operator logic within the fixed PyVRP architecture rather than merely applying local patches to existing operators. Because POP has relatively modular, decoupled rules, we ablate the POP operator generated by EvoHGS after 1,000 LLM queries on CVRP, disabling one rule at a time to identify which specific rules drive the improvement. 
While the first parent remains a tournament winner selected by biased fitness (breaking ties via penalised cost), the second parent is drawn from the remaining population to prevent self mating. Instead of greedily accepting the first tournament winner whose diversity to the first parent falls within $[lb, ub]$, the operator collects both the winner and runner up from each tournament into a candidate pool, adds a diversity penalty to each candidate's biased fitness, and picks the lowest scoring mate (again breaking ties by penalised cost).
Disabling any of these components degrades performance, confirming that they work together to drive the gain. For algorithm designers, the takeaway is straightforward: jointly scoring a candidate pool on fitness and diversity outperforms rigid thresholds. Even within mature, expert-crafted solvers, EvoHGS can still uncover simple algorithmic refinements that human designers tend to miss.

\section{Broader Impacts}
\label{app:broader_impact}
EvoHGS demonstrates how LLM-guided evolutionary search can systematically improve heuristic optimization algorithms, with potential positive impacts in logistics efficiency and transportation. In addition, it points toward a broader paradigm where LLM-generated components may be iteratively refined through feedback-driven evolutionary processes, while also raising considerations around the computational cost of co-evolutionary training and the need for auditability of LLM-generated operators.

\section{Licenses of External Assets}
\label{app:licenses}

The licenses and URLs of all external codebases, models, and software used in this work are summarized in Table~\ref{tab:licenses}. 
We acknowledge the original authors of these resources and ensure that their licenses and terms of use are properly respected.

\begin{table}[H]
\centering
\scriptsize
\setlength{\tabcolsep}{3pt}
\renewcommand{\arraystretch}{1.0}
\caption{\textbf{Summary of licenses for external assets used in this work.}}
\label{tab:licenses}
\begin{adjustbox}{max width=\textwidth}
\begin{tabular}{lccc}
\toprule
\textbf{Resource} & \textbf{Type} & \textbf{License} & \textbf{URL} \\
\midrule
Qwen3-8B & Model & Apache-2.0 License & \url{https://huggingface.co/Qwen/Qwen3-8B} \\
Qwen3-14B-Instruct & Model & Apache-2.0 License & \url{https://huggingface.co/OpenPipe/Qwen3-14B-Instruct} \\
verl & Code & Apache-2.0 License & \url{https://github.com/verl-project/verl} \\
\midrule
PyVRP & Code & MIT License & \url{https://github.com/PyVRP/PyVRP/releases/tag/v0.12.2} \\
OR-Tools & Code & Apache-2.0 License & \url{https://developers.google.com/optimization} \\
POMO & Code & Available online & \url{https://github.com/yd-kwon/POMO/tree/master} \\
MvMOE & Code & Available online & \url{https://github.com/RoyalSkye/Routing-MVMoE} \\
RouteFinder & Code & MIT License & \url{https://github.com/ai4co/routefinder} \\
\midrule
ReEvo & Code & MIT License & \url{https://github.com/ai4co/reevo} \\
EvoTune & Code & MIT License & \url{https://github.com/CLAIRE-Labo/EvoTune} \\
OpenEvolve & Code & Apache-2.0 License & \url{https://github.com/codelion/open-evolve} \\
\bottomrule
\end{tabular}
\end{adjustbox}
\end{table}


\clearpage
\endgroup



\end{document}